\documentclass[10pt,twocolumn,letterpaper]{article}

\usepackage[pagenumbers]{cvpr}   %

\usepackage{etoolbox}

\usepackage{microtype}
\usepackage{etoolbox}
\makeatletter
\renewcommand{\cvprsection}{\@startsection{section}{1}{\z@}%
  {-.75\baselineskip}{7pt}{\large\bfseries}}
\renewcommand{\cvprsubsection}{\@startsection{subsection}{2}{\z@}%
  {-.6\baselineskip}{5pt}{\elvbf}}
\renewcommand{\paragraph}{\@startsection{paragraph}{4}{\z@}%
  {-.5\baselineskip}{-1em}{\normalfont\normalsize\bfseries}}
\makeatother
\makeatletter
\AtBeginEnvironment{thebibliography}{\clubpenalty=10000\@clubpenalty=10000\widowpenalty=10000}
\makeatother
\definecolor{cvprblue}{rgb}{0.21,0.49,0.74}
\usepackage[breaklinks,colorlinks,allcolors=cvprblue]{hyperref}

\def\confName{CVPR}
\def\confYear{2027}

\usepackage[T1]{fontenc}
\usepackage{iftex}
\ifPDFTeX
  \usepackage{CJKutf8}
\else
  ="[FandolSong-Regular.otf]" at 10pt
\fi
\usepackage{pifont}

\ifPDFTeX
  
\else
  
\fi

\newif\ifshowoldtext
\showoldtexttrue
\newcommand{\old}[1]{\ifshowoldtext\textcolor{red}{#1}\fi}

\let\wasdTemplateEqref\eqref

\usepackage{amsmath,amsfonts,bm}

\def\eqref#1{equation~\ref{#1}}

\def\1{\bm{1}}

\DeclareMathAlphabet{\mathsfit}{\encodingdefault}{\sfdefault}{m}{sl}
\SetMathAlphabet{\mathsfit}{bold}{\encodingdefault}{\sfdefault}{bx}{n}

\let\eqref\wasdTemplateEqref

\newif\ifshowrevisions
\showrevisionstrue
\newenvironment{newcontent}{\begingroup}{\par\endgroup}
\renewcommand{\old}[1]{\ifshowrevisions\textcolor{red}{#1}\fi}

\newcommand{\toolname}{WASD}

\newif\ifbibliographyready
\bibliographyreadytrue
\newif\ifincludesupplement
\includesupplementtrue

\title{\toolname{}: Writing Agents Steer Dreams}

\author{%
  Xi Lin$^{1,*,\dagger,\S}$ \quad Zhixu Li$^{1,2,*,\dagger}$ \quad Wenqian Zhang$^{2,*}$ \quad
  Zhenghao Ni$^{3,\S}$ \quad Dayong Fang$^{4,\S}$ \quad Jiachen Li$^{1,\ddagger}$ \\
  {\normalsize $^{1}$Georgia Institute of Technology \quad $^{2}$University of California, Riverside} \\
  {\normalsize $^{3}$University of Toronto \quad $^{4}$University of Michigan, Ann Arbor}
}

\begin{document}
\maketitle
\iftoggle{cvprfinal}{%
  {\renewcommand{\thefootnote}{\fnsymbol{footnote}}%
   \footnotetext[1]{Equal contribution among the first three authors; random order.}%
   \footnotetext[2]{Project Lead.}%
   \footnotetext[3]{Corresponding Author: jiachen\_li@gatech.edu.}%
   \footnotetext[4]{Work done at the Trustworthy Autonomous Systems Laboratory.}}%
}{}
\begin{newcontent}
\begin{abstract}
General-purpose agents offer strong spatial and task reasoning but
are too slow for closed-loop control; robotic foundation models
(RFMs) act at the control rate but struggle in out-of-distribution states.
Combining them is a natural choice but requires a lightweight interface
for agents to reliably steer the RFM. We introduce
\textbf{W}riting \textbf{A}gents \textbf{S}teer \textbf{D}reams (\toolname{}), which
steers a World Action Model (WAM) by selectively
rewriting its imagined future. This interface works across WAMs, improving
recovery success by 15.3\% absolute over the same
correction in language. \toolname{} has two variants:
\toolname{}-Zero and \toolname{}-Tune. In \toolname{}-Zero, the agent reads and edits
predicted futures once before and once during execution, without retraining.
On LIBERO-Recover, it raises OpenWAM from 52.2\% to
67.0\% and Cosmos from 42.7\% to 61.4\%, matching oracle guidance with
over 40 times fewer tokens than an agent harness. However, even with oracle guidance
throughout execution, some failures remain unresolved,
suggesting that guidance alone cannot compensate for missing specific
execution skills. \toolname{}-Tune therefore additionally incorporates
automatically generated successful guided rollouts and a small amount
of agent-generated skill data into post-training and calibrates the
applicability of runtime guidance, reaching a
state-of-the-art 71.8\% and exceeding naive
post-training (50.1\%). Real-robot experiments further
demonstrate the effectiveness of the approach. Project website:
{\urlstyle{same}\url{https://wasd-tasl.github.io/}}.
\end{abstract}

\par\vspace{-12pt}
\section{Introduction}
\label{sec:intro}

As multimodal agents such as GPT demonstrate strong spatial intelligence
and generalizable reasoning capabilities, general-purpose agents become
increasingly promising for robotic
control~\cite{chen2026robodojo,chen2026robotwin2}
and can achieve state-of-the-art performance with well-designed
harnesses~\cite{li2026solve,gao2026hexashell}.
However, high inference latency and the need for multi-round interaction hinder its use as a high-frequency closed-loop policy.
Robotic foundation models (RFMs) for manipulation complement agents by generating actions at the robot's control rate. Yet policies
trained primarily by imitation can struggle in out-of-distribution states,
including those reached after a failed action~\cite{fei2025liberoplus,liu2026liberorecover}.
Limited demonstration coverage and imbalanced visual and linguistic
diversity within each demonstration
can also encourage visual
shortcuts~\cite{fang2026visionoverrideslanguage,lian2026langforce} and language
shortcuts~\cite{li2025confinedvla}, weakening the connection
between the scene, instruction, and intended behavior.

\begin{figure}[t]
  \centering
  \includegraphics[width=\linewidth,trim=0 137 0 73,clip]{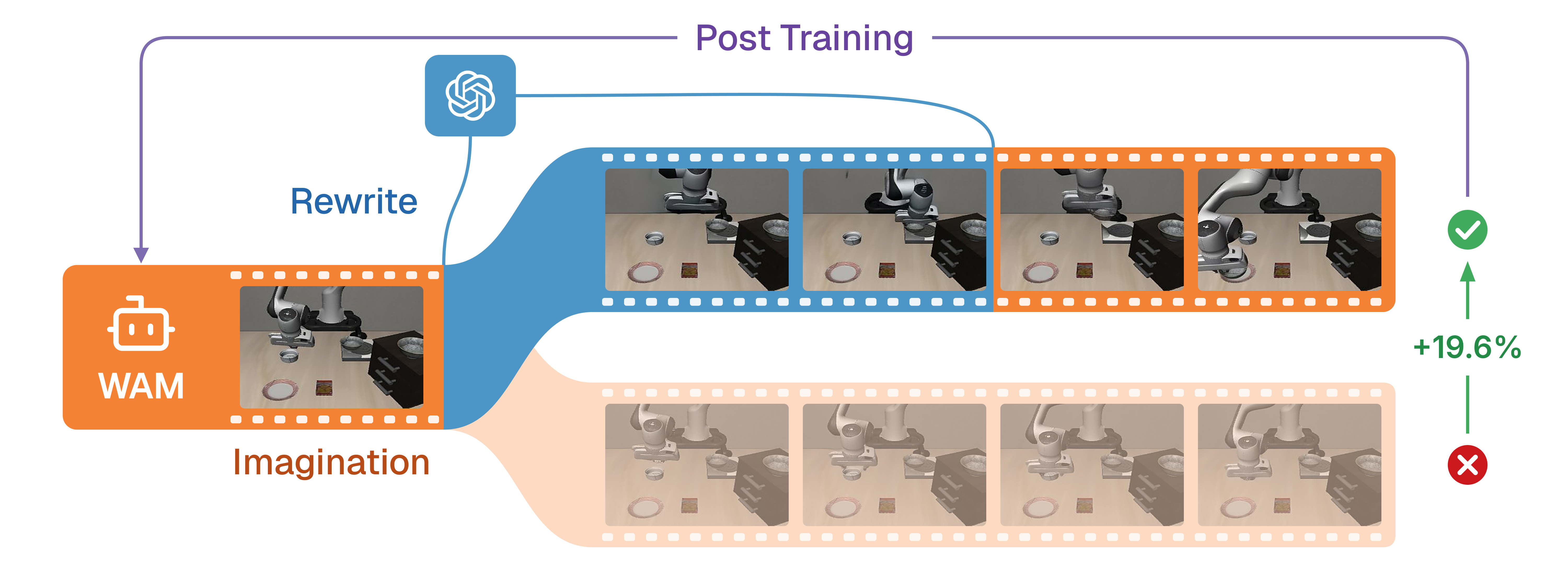}
  \caption{\toolname{} lets an agent (blue) steer a WAM (orange) by rewriting
the WAM's imagined future at runtime. A single runtime rewrite redirects the
WAM toward success, and successful guided rollouts are then used to
post-train the WAM. Averaged over all LIBERO-Recover episodes,
\toolname{}-Tune raises the recovery success of OpenWAM~\cite{wang2026openwam}
from 52.2\% to 71.8\% (+19.6 points).}
  \label{fig:teaser}
\end{figure}

Combining agents and RFMs is a natural direction: delegate spatial and task
reasoning to a general-purpose agent while retaining the RFM for action
generation. Existing approaches often emphasize the agent harness, its
prompts, tools, and orchestration~\cite{zhang2026harnessvla,sera2026,liu2023reflect,li2026spotter},
or adapt the robot policy through costly
post-training~\cite{nvidia2026gr00t2,hu2025rac,liu2026recova,teng2026agenticteacher}. Less attention is paid to how agent decisions enter the
policy's modality interfaces and reliably change its behavior at runtime. The two most common interfaces have clear drawbacks. Language is cheap for the agent to
write, but RFMs often follow it weakly because of the language shortcuts
above. Letting the agent output actions avoids this, but puts a slow model
inside the control loop and gives up the RFM's action skill. We argue that
effective integration requires \textbf{an interface that is lightweight for the agent
and reliably steers the RFM}.

We study this integration through failure recovery, a persistent bottleneck
for general manipulation~\cite{liu2026liberorecover,hu2025rac}. Recovery requires both out-of-distribution correction~\cite{wu2026dualanchoring} and task-level decisions about when to retry or pursue a fallback subgoal~\cite{lin2026batnav}. We introduce \textbf{W}riting \textbf{A}gents \textbf{S}teer \textbf{D}reams (\toolname{}), which steers a World Action Model (WAM)
by selectively rewriting its imagined future at runtime
(Figure~\ref{fig:teaser}).
\toolname{} has two variants (Figure~\ref{fig:overview}): \toolname{}-Zero for
runtime imagination rewriting, and \toolname{}-Tune for additional WAM post-training.
A WAM jointly predicts future images and
actions, exposing a visual plan that the agent can inspect and edit.
Editing this plan yields a 15.3\% absolute gain in success
rate over conveying the same correction through
the language instruction (Section~\ref{sec:rq3}).
This suggests that predicted futures offer a better interface for agent guidance.

\looseness=-1 In \toolname{}-Zero (Fig.~\ref{fig:overview}),
the agent performs one read-and-edit pass before execution and one during
execution. It decides the runtime pass timing using task context and heuristic rules. At each pass, the agent reads the predicted future and current observation to decide whether to rewrite it.
The agent's guidance can correct the target manipulation
and approach route at the trajectory level or steer task-level recovery behaviors,
such as retrying a failed grasp or proceeding to placement.
Agent-corrected waypoints are rendered into future
images and encoded into the WAM's latent space. These latents are pinned at
selected future positions throughout denoising, guiding the WAM to generate
actions.
\toolname{}-Zero achieves large zero-shot gains across WAMs and, on OpenWAM~\cite{wang2026openwam},
matches oracle guidance that guides the WAM with ground-truth demonstration images throughout execution,
suggesting that agent guidance can be effective with a single runtime edit.

However, even with oracle guidance throughout execution, most
LIBERO-Recover Goal-suite failures remain unresolved, indicating that guidance
alone cannot overcome the WAM's execution limitations
(Table~\ref{tab:main}). Runtime imagination rewriting steers a frozen WAM but
does not teach it missing recovery skills.
\toolname{}-Tune therefore complements runtime guidance with post-training on
automatically collected guided successes, agent-generated skill data, and
official demonstrations, strengthening the WAM's recovery capabilities and
achieving state-of-the-art performance on LIBERO-Recover.
Our contributions are threefold:
\begin{itemize}
\item We introduce \toolname{}-Zero, a lightweight framework for agents
to steer WAMs, and \toolname{}-Tune, a post-training pipeline that learns
from successful agent-guided rollouts and calibrates the applicability of
runtime guidance.
\item We identify and validate imagination rewriting as a preferable mechanism
for agents to steer WAMs across base models, and a single runtime rewrite can
be enough.
\item We evaluate \toolname{} across model architectures and environments.
\toolname{}-Zero improves OpenWAM and Cosmos by 14.8 and 18.7 percentage points with over 40 times fewer tokens than an agent harness.
\toolname{}-Tune reaches a state-of-the-art 71.8\% on LIBERO-Recover,
versus naive post-training (50.1\%). Ablations validate our design.
\end{itemize}

\begin{figure*}[t]
  \centering
  \includegraphics[width=\textwidth,trim=0 65 0 64,clip]{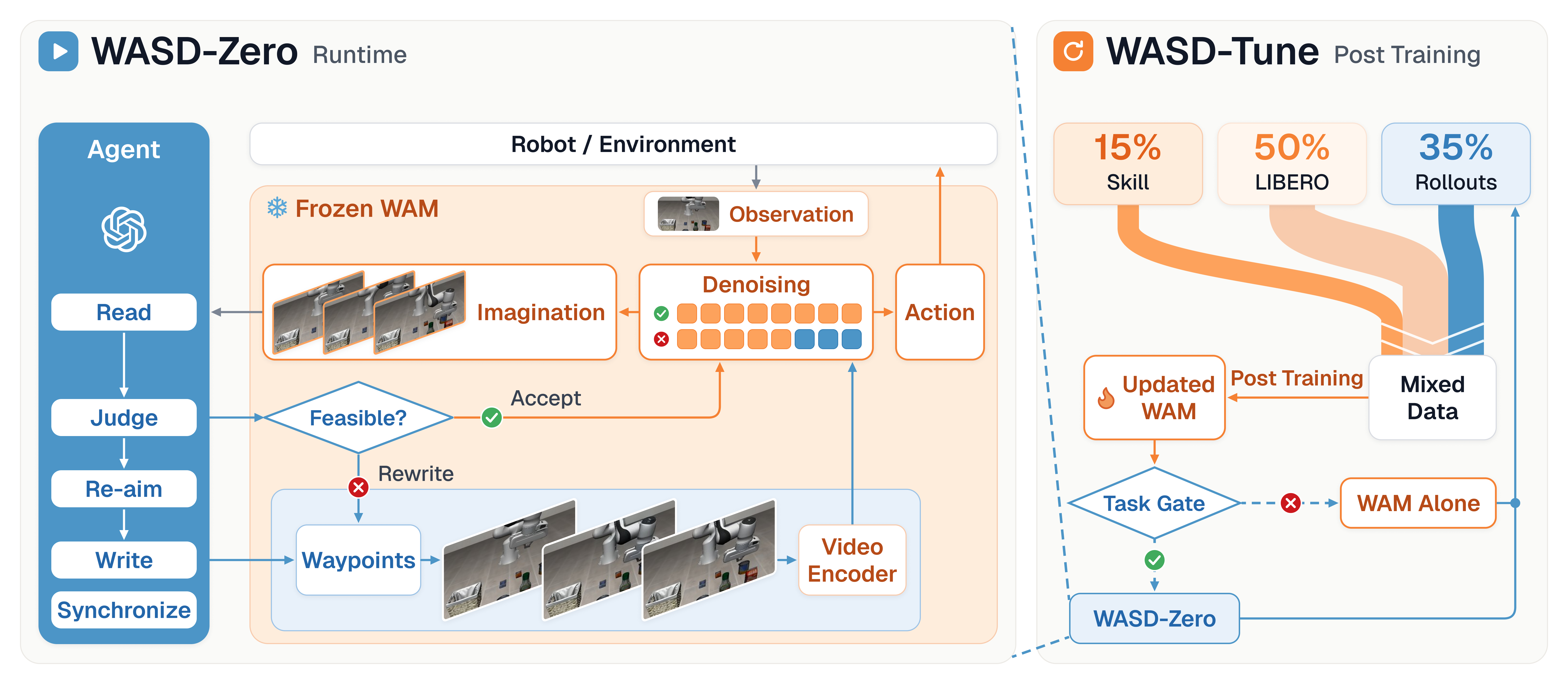}
  \caption{Overview of \toolname{}, with \toolname{}-Zero on the left and
\toolname{}-Tune on the right. In \toolname{}-Zero, the agent reads the WAM's
imagined future before the first action and after a failed grasp or drop, and
judges whether the plan is feasible. A feasible plan is executed unchanged;
otherwise, the agent rewrites it, and the rendered frames are encoded and
pinned into the future latent slots while the frozen WAM generates the action
chunk. In \toolname{}-Tune, successful guided rollouts join original LIBERO
demonstrations that have no recovery and agent-generated skill data to post-train the WAM, the
updated WAM replaces the original one in the same loop, and a task gate
decides for each task whether \mbox{\toolname{}-Zero guidance} is still applied, as set once on a small calibration set.}
  \label{fig:overview}
\end{figure*}

\begingroup\color{black}
\section{Related Work}
\label{sec:related}

\noindent\textbf{World Action Models.}
\looseness=-1 World Action Models (WAMs) couple future visual prediction with action
generation~\cite{ye2026dreamzero,shen2026wamsurvey}. Cascaded methods translate predicted videos
or subgoal images into actions through inverse dynamics or goal-conditioned
policies~\cite{du2023unipi,black2023susie}, whereas joint methods generate future frames and actions within a unified
architecture~\cite{zhu2025uwm,kim2026cosmospolicy,ye2026dreamzero,wang2026openwam}. Recent analyses
study asynchronous alignment~\cite{lin2026resync} and how predicted futures affect
actions~\cite{zhang2026utilitywam}. Other variants use predictive visual features
or training-only video prediction~\cite{hu2024vpp,yuan2026fastwam}. Future
prediction also supports cooperative motion prediction and
multi-robot navigation~\cite{wang2025cmp,wang2026coopuq,lyu2026cognitivenav}.
Imagined futures support planning~\cite{kim2026cosmospolicy} and verification with
language-guided recovery~\cite{qin2026favor}, while demonstration videos, visual
subgoals, or plans guide policies trained to follow
them~\cite{zhou2026zerowam,gong2026vigar,chou2026vflash}. CAG~\cite{kim2026cag} reweights instruction tokens at sampling time, while B2FF~\cite{shin2026b2ff} trains a milestone selector offline and overwrites a frozen VLA's
future-image tokens with a selected pre-imagined milestone. In contrast, \toolname{} brings an external agent's
spatial understanding and reasoning into the WAM's video and action denoising
process through runtime imagination rewriting.

\noindent\textbf{Agents for Robotic Control.}
General-purpose agents exhibit spatial grounding and closed-loop
reasoning~\cite{wang2026acebrain,wang2026justrua} and are evaluated on demanding real-world
tasks~\cite{sun2026agentslastexam}. They control robots through three routes: direct action
generation, where the agent outputs robot actions itself~\cite{galbot2026astra,
yang2026astranomy}; policy orchestration, where the agent wraps a learned policy, through
corrective planning~\cite{liu2023reflect}, harnesses over frozen
VLAs~\cite{zhang2026harnessvla,sera2026}, or repair and action
override~\cite{li2026spotter,yang2026astranomy}; and steerable interfaces that train policies
to follow agent-issued visual prompts~\cite{jiang2026arwam, nvidia2026gr00t2} or guide action
denoising with VLM-generated rewards~\cite{liu2026vls}. Language models also decompose
instructions for one or many robots and coordinate them through
communication~\cite{zhang2025lammap,zhang2026commcp}. Complementary work studies how high-level
guidance shapes robot learning and behavior, through VLM saliency~\cite{gong2026autofocusil},
and preference alignment~\cite{wang2026drivemyway,li2026liberoperm}. The above agent-control
approaches typically require repeated agent queries or interface training. In contrast,
\toolname{}-Zero lets the agent supply reasoning and WAM supplies actions: a single
runtime imagination rewrite can suffice, without retraining or querying the agent each step.

\noindent\textbf{Failure Recovery for Manipulation.}
\looseness=-1 Failure recovery requires completing a task from a failed, usually
out-of-distribution state. LIBERO-Recover evaluates policy-generated failure
states~\cite{liu2026liberorecover} on LIBERO~\cite{liu2023libero}. Approaches to this problem
include runtime correction and learning from experience. At runtime, LLMs and VLMs diagnose
failures from robot experience~\cite{liu2023reflect,duan2024aha} and correct them through
language~\cite{shi2024yay}, actions~\cite{lin2025failsafe}, visual
milestones~\cite{shin2026b2ff}, or recovery skills~\cite{liu2026recova}. Language corrections
face unreliable instruction following and mid-execution
steerability~\cite{chen2026resteer,fang2026visionoverrideslanguage}. Complementary approaches
learn from corrective trajectories. RaC~\cite{hu2025rac} fine-tunes policies on human
interventions that return the robot to familiar states and demonstrate corrective actions.
Recovery experience can also be generated by agents: Recova~\cite{liu2026recova} collects
agent-generated rollouts for separate task and recovery policies, and
Agentic-Teacher~\cite{teng2026agenticteacher} generates successful continuations from failed
VLA rollouts for post-training. \toolname{} instead lets an external agent correct the WAM's
imagined future at runtime while the WAM generates recovery actions. Successful guided rollouts then
supply high-quality recovery data for WAM post-training.

\par\endgroup

\nocite{huang2026synctwin,gong2026hierarchicalresidual,gao2025guides,liu2026pacer,yan2025rdd,li2026touchscale,shan2026physicalinteraction}
\begingroup\color{black}
\section{Problem Definition}
\label{sec:problem}

\looseness=1 For a manipulation task with instruction $\ell$ and goal state set
$\mathcal{G}_{\ell}$, a policy chooses actions
$a_t\sim\pi(\cdot\mid h_t,\ell)$ from observation--action history $h_t$.
Each recovery episode begins execution at $t=0$ from a failure state
$s_0\notin\mathcal{G}_{\ell}$ without resetting the scene. Runtime spans the first action step to episode termination, upon task completion or exhaustion of the $T$-step budget.
A recovery trajectory $\tau$ succeeds if it reaches the original task's goal under this budget:
\begin{equation}
\operatorname{Rec}(\tau,\ell)
=\mathbf{1}\!\left[\exists\,t\in\{1,\ldots,T\}:\ s_t\in\mathcal{G}_{\ell}\right].
\label{eq:recovery_success}
\end{equation}
\par\endgroup

\section{Method}
\label{sec:method}

\looseness=-1 \toolname{} has two variants that share one runtime loop
(Figure~\ref{fig:overview}). \toolname{}-Zero lets an agent steer a frozen
WAM at runtime. Its key idea is to write the agent's correction into the
WAM's imagined future, a variable that the WAM already denoises and acts on,
so the WAM remains the only source of actions and needs no retraining.
Section~\ref{sec:imagination-editing} describes how a correction enters the
WAM, and Section~\ref{sec:agent} describes how the agent decides what to
write and when. \toolname{}-Tune targets the failures that guidance cannot
fix, where the plan is right but the WAM lacks the skill to carry it out.
Section~\ref{sec:posttraining} describes how it post-trains the WAM on data
that \toolname{} produces itself and decides, for each task, whether runtime
guidance still helps.

\subsection{Writing into the Imagination}
\label{sec:imagination-editing}

\looseness=-1 The first component of \toolname{}-Zero lets the agent change what the WAM
does without changing the WAM's weights or inputs. It sidesteps the weak
language following of robot policies (Section~\ref{sec:intro}) by expressing
the correction in the representation that the WAM already uses to generate
actions. Given observation $o_t$ and instruction $\ell$, a WAM jointly
denoises latents $z$ of future frames and an action chunk $a$,
$(z,a)\sim p_\theta(\cdot\mid o_t,\ell)$. Because the two are generated
together, the actions follow the future that the model settles on. To change
the plan, the agent specifies corrected future frames $\tilde x$. The WAM's
own video encoder $E$ maps them to latents $\tilde z=E(\tilde x)$, which
replace the imagined latents at selected future positions $M$ throughout
denoising, and the WAM generates the action chunk conditioned on this pinned
future: $a\sim p_\theta(a\mid o_t,\ell,\ z_M=\tilde z_M)$.

Writing into the imagination needs no training and applies to any WAM with a
video branch. The weights stay frozen, and when the agent keeps the plan, the
WAM runs exactly as released. The interface only needs read and write access
to the future latents, so we apply the same procedure to OpenWAM and Cosmos
and adapt only the chunk length and frame layout. This differs from
conditioning a policy on goal images or visual subgoals, which must be added
to the policy's input and learned in training. The imagined future is instead
a variable that the WAM already denoises and acts on, so an edit is expressed
in the model's own representation, which is why the WAM follows it closely
(Section~\ref{sec:interface}).

\looseness=-1 An edit takes one of two forms, and a light rendering step turns it into
frames. A \emph{route} shows the gripper moving along a few image-space
waypoints with gripper heights, which the agent places to approach a target
object or a placement location. A \emph{stop-and-close} edit takes a point on
the WAM's own predicted trajectory and shows the gripper stopping there and
closing. In simulation, we draw the arm at the planned poses into the current
camera images using the robot's kinematic model and calibrated RGB-D cameras,
fill the vacated pixels from earlier views and an off-the-shelf inpainting model, and use no object state (Appendix~\ref{supp:implementation}). On the real robot, an image-editing model
draws the same edit into the camera frames (Section~\ref{sec:real_robot}).
The frames only need to be plausible enough for the encoder, because the WAM
supplies the motion.

\subsection{Deciding What and When to Write}
\label{sec:agent}

\looseness=-1 The second component of \toolname{}-Zero decides whether the WAM's current
plan needs a correction and, if so, what to write. It stops the robot for the slow agent only at two moments, so the agent stays out of the control loop, and it
keeps every edit consistent with the state it was computed from.

At each decision point, the agent reads, judges, re-aims, and writes. The WAM
first denoises a candidate chunk without executing it. The agent \emph{reads}
a few decoded future frames together with the current head and wrist images,
reference images of the task, and the gripper state. It then \emph{judges}
whether the plan reaches for the requested object, heads to the right place,
and agrees with what the gripper holds; for example, a plan that moves on to
placement after a missed grasp fails this check because the hand is empty.
A plan that passes is executed unchanged. Otherwise, the agent \emph{re-aims}
by locating the target in the current image and confirming it on a zoomed-in
crop, so that later edits follow the object after it slips or moves, and then \emph{writes} a route or stop-and-close edit. All prompts are listed in Appendix~\ref{supp:prompts}.

The agent is consulted at two moments, and execution is synchronized with it.
The first moment is before the first action, while the robot is still. The
second is during execution, after a failed grasp or drop, which we detect
from the gripper finger positions alone. Between these moments, the WAM acts
freely, and the agent keeps reading the imagination in the background without
stopping the robot. To keep the agent and the robot \emph{synchronized},
execution waits for the agent at the two decision moments, so every edit
refers to the state it was computed from. An edit made in the background is
applied at the next chunk boundary and re-anchored to the current hand pose.
In a typical successful episode, the robot does not stop again after its
first action.

\begin{table*}[t]
  \centering\small
  \newcommand{\srup}[1]{\textsuperscript{\normalfont\color{green!45!black}\ensuremath{\uparrow}#1}}
  \newcommand{\srdown}[1]{\textsuperscript{\normalfont\color{red!80!black}\ensuremath{\downarrow}#1}}
  \newcommand{\srsame}{\textsuperscript{\normalfont\color{gray}=0.0}}
  \newcommand{\orc}[2]{\textcolor{gray}{#1\textsuperscript{\normalfont\ensuremath{\uparrow}#2}}}
  \caption{Recovery success (\%) on LIBERO-Recover. \toolname{}-Zero improves
both WAMs, and \toolname{}-Tune, our post-trained OpenWAM$^{*}$ with gated
guidance, gives the best non-privileged result. Superscripts give changes in
percentage points relative to the first row of each block (OpenWAM, Cosmos,
and OpenWAM with naive post-training); gray rows are oracle guidance, which
uses privileged information; bold marks the best non-privileged result in
each of the reported columns.}
  \label{tab:main}
  \setlength{\tabcolsep}{4pt}
  \begin{tabular*}{\textwidth}{@{\extracolsep{\fill}}lcccc@{}}
    \toprule
    Method & Recover-Spatial & Recover-Object & Recover-Goal & Recover-All \\
    \midrule
    OpenWAM & 58.8 & 53.4 & 28.2 & 52.2 \\
    \textcolor{gray}{OpenWAM + \toolname{}-Zero-oracle} & \orc{71.4}{12.6} & \orc{75.1}{21.7} & \orc{36.4}{8.2} & \orc{66.4}{14.2} \\
    OpenWAM + \toolname{}-Zero & 72.3\srup{13.5} & 76.8\srup{23.4} & 34.2\srup{6.0} & 67.0\srup{14.8} \\
    \midrule
    Cosmos & 52.7 & 37.1 & 18.0 & 42.7 \\
    Cosmos + \toolname{}-Zero & 71.6\srup{18.9} & 66.1\srup{29.0} & 20.4\srup{2.4} & 61.4\srup{18.7} \\
    \midrule
    OpenWAM, naive post-training & 46.9 & 64.5 & 38.4 & 50.1 \\
    OpenWAM$^{*}$ & 69.5\srup{22.6} & 74.9\srup{10.4} & \textbf{55.4}\srup{17.0} & 68.5\srup{18.4} \\
    \textcolor{gray}{OpenWAM$^{*}$ + \toolname{}-Zero-oracle} & \orc{74.9}{28.0} & \orc{84.5}{20.0} & \orc{52.6}{14.2} & \orc{73.7}{23.6} \\
    OpenWAM$^{*}$ + \toolname{}-Zero & 73.5\srup{26.6} & 77.3\srup{12.8} & 50.4\srup{12.0} & 70.5\srup{20.4} \\
    OpenWAM$^{*}$ + \toolname{}-Zero + task gate (\toolname{}-Tune) & \textbf{74.0}\srup{27.1} & \textbf{77.7}\srup{13.2} & \textbf{55.4}\srup{17.0} & \textbf{71.8}\srup{21.7} \\
    \bottomrule
  \end{tabular*}
\end{table*}

\subsection{Post-Training on Guided Rollouts}
\label{sec:posttraining}
\label{sec:coupling}

\toolname{}-Tune addresses the failures that remain even with correct
guidance, such as contact-rich grasps that call for a skill the WAM never learned. It post-trains the WAM on data that
\toolname{} produces itself and decides for each task whether runtime guidance
should still be applied.

The training data come from \toolname{} itself rather than from
hand-collected recovery demonstrations. \toolname{}-Zero guides the original
WAM from failure states, and we keep the successful rollouts. For skills the
WAM lacks, an agent writes skill code that runs in the simulator, and its
successful executions add further trajectories. All of these failure states
are disjoint from the evaluation episodes.
Figure~\ref{fig:data_mixture}(a) shows the resulting mixture: official
LIBERO demonstrations (50\%), guided rollouts (35\%), and agent-generated
skill data (15\%). Naive post-training, our baseline, replaces the generated
half with the recovery demonstrations released with LIBERO-Recover
(Figure~\ref{fig:data_mixture}(b)).

We fine-tune the WAM's video and action backbones on this mixture, starting
from OpenWAM's base checkpoint. To keep the skills that the released policy
already has, we combine checkpoints of the run with the released weights by
weight averaging~\cite{wortsman2022wiseft,wortsman2022soups}, as detailed in
Appendix~\ref{supp:posttraining}.
%
A task gate then decides where guidance still helps the post-trained WAM.
The post-trained WAM replaces the original one in the same runtime loop
(Figure~\ref{fig:overview}, right). Because it now solves some tasks on its
own, an edit can get in the way on those tasks, so we calibrate the gate on a
small calibration split: for each task, we compare the post-trained WAM with
and without guidance and keep the better mode (Appendix~\ref{supp:posttraining}). The gate is fixed per task and
never looks at an episode's outcome or the simulator state. \toolname{}-Tune
is the post-trained WAM with this gate, and we report it on the full benchmark (Table~\ref{tab:main}) and on the episodes \mbox{held out from calibration (Section~\ref{sec:rq2})}.

\section{Experiments}
\label{sec:experiments}

\looseness=1 After describing the setup (Section~\ref{sec:setup}), we answer four
questions. Does \toolname{}-Zero improve recovery across WAMs, and how does it
compare with systems that give the agent a larger role
(Section~\ref{sec:rq1})? Does post-training add to guidance, including on the
hardest failures and on standard tasks (Section~\ref{sec:rq2})? Why does
writing into the imagination work, when should the agent intervene, and which
components matter (Section~\ref{sec:rq3})? Does \toolname{}-Zero carry over from simulation \mbox{to a physical robot arm (Section~\ref{sec:real_robot})}?

\begin{figure}[t]
  \centering
  \includegraphics[width=\linewidth,trim=0 71 0 75,clip]{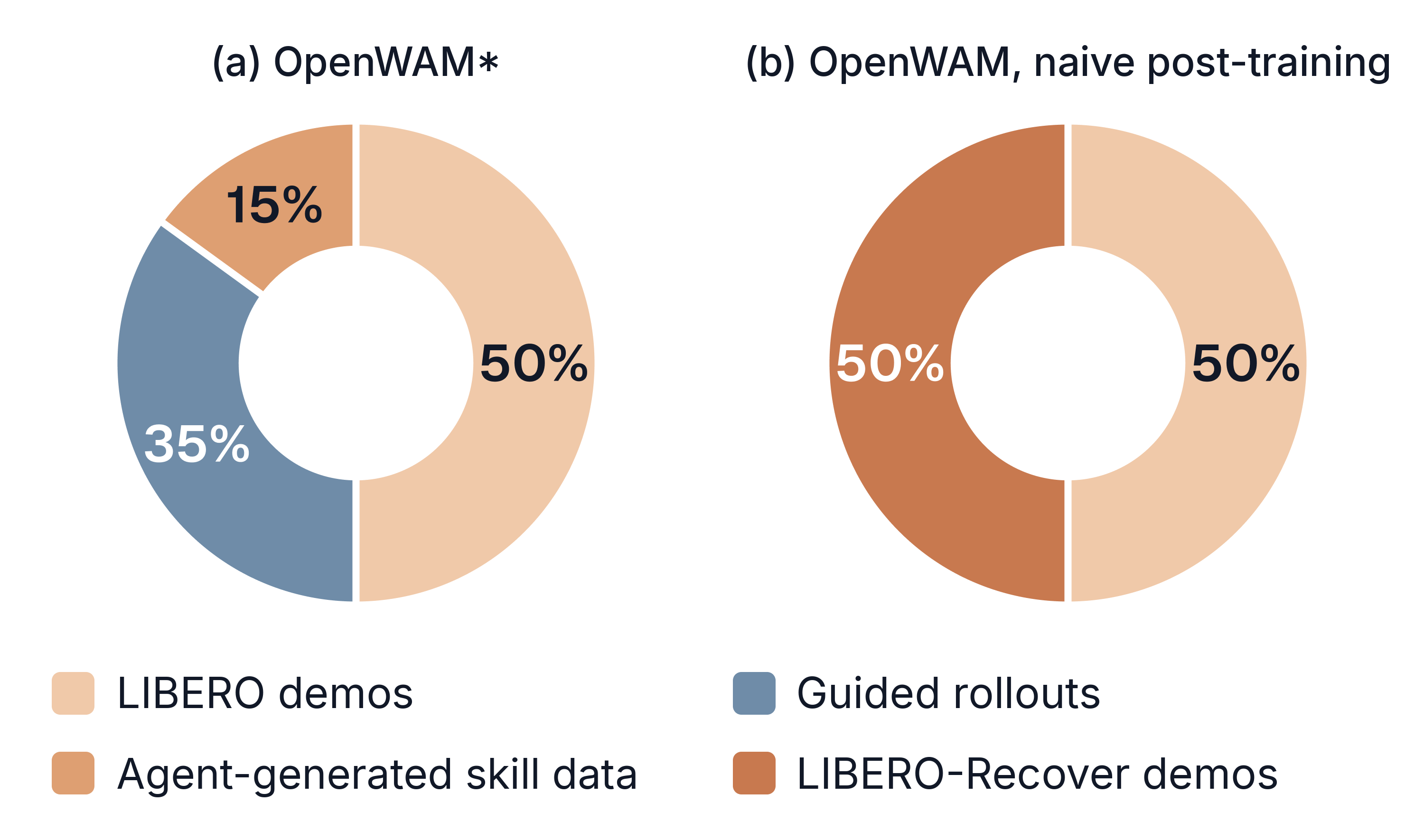}
  \caption{Post-training data mixtures of our method (a) and the naive baseline
(b). (a) For OpenWAM$^{*}$, half of the data are official LIBERO
demonstrations, and the other half is generated by \toolname{}: successful
OpenWAM rollouts guided by \toolname{}-Zero (35\%) and agent-generated skill
data (15\%), with no hand-collected recovery demonstrations. (b) Naive
post-training replaces the generated half with the recovery demonstrations
released with LIBERO-Recover, which cover all task-required skills.}
  \label{fig:data_mixture}
\end{figure}

\begin{table*}[t]
  \centering\small
  \setlength{\tabcolsep}{4pt}
  \caption{Comparison with agent-centric systems under the same inference-time
budget. Entries are recovery success (\%) and median tokens per episode, with
the multiple of \toolname{}-Zero's count in parentheses. \toolname{}-Zero
rates are from Table~\ref{tab:main}; the baselines and all token counts are
measured on a shared evaluation split, on which OpenWAM + \toolname{}-Zero
reaches 67.8\%.}
  \label{tab:agents}
  \begin{tabular*}{\textwidth}{@{\extracolsep{\fill}}lccccc@{}}
    \toprule
    Method & Recover-Spatial & Recover-Object & Recover-Goal & Recover-All & Tokens/ep. ($\times$ ours) \\
    \midrule
    $\pi_{0.5}$ + GT subtasks & 46.0 & 58.4 & 24.0 & 45.5 & -- \\
    OpenWAM + Harness~\cite{zhang2026harnessvla} & 48.2 & 63.6 & 20.0 & 47.3 & 1.30M (43$\times$) \\
    GPT-as-Policy~\cite{galbot2026astra} & 27.0 & 24.7 & 12.0 & 23.5 & 10.06M (333$\times$) \\
    OpenWAM + \toolname{}-Zero & \textbf{72.3} & \textbf{76.8} & \textbf{34.2} & \textbf{67.0} & 30.2k (1$\times$) \\
    \bottomrule
  \end{tabular*}
\end{table*}

\begin{table}[!t]
  \centering\small
  \setlength{\tabcolsep}{2.5pt}
  \caption{Agent requests of \toolname{}-Zero on OpenWAM. Calls per episode and median latency per call are measured on a 70-episode sample drawn from the main run.}
  \label{tab:agent_requests}
  \begin{tabular*}{\linewidth}{@{\extracolsep{\fill}}lp{.37\linewidth}cc@{}}
    \toprule
    Request & Sent & Calls/ep. & Latency (s) \\
    \midrule
    Read and judge & start, failure-stop,\newline background & 4.9 & 24.9 \\
    Point, first time & before the first action & 1.0 & 6.6 \\
    Point, re-aim & before a later approach & 0.8 & 8.0 \\
    Confirm & after every point & 1.6 & 7.3 \\
    Route & after a confirmed point & 1.6 & 15.3 \\
    \bottomrule
  \end{tabular*}
\end{table}

\subsection{Experimental Setup}
\label{sec:setup}

We evaluate on LIBERO-Recover~\cite{liu2026liberorecover}, a benchmark in
which every episode starts from a failure state. We report success rates on the Spatial, Object, and Goal suites
and over all episodes (Recover-All), and we give differences in percentage points (pp); Appendix~\ref{supp:protocol} gives further details of the protocol and statistics.

We apply \toolname{} to two WAMs, OpenWAM~\cite{wang2026openwam} and Cosmos,
and use GPT-6 as the agent throughout. OpenWAM$^{*}$ denotes our post-trained
OpenWAM, and naive post-training denotes the baseline mixture, both described
in Section~\ref{sec:posttraining}.

\looseness=-1 We compare with three groups of baselines. Oracle guidance
(\toolname{}-Zero-oracle) is a privileged reference that guides the WAM with successful
demonstration images throughout execution, whereas \toolname{}-Zero stops the robot for the agent only before execution and after a failure. Three systems give the agent a larger role: $\pi_{0.5}$ with
ground-truth subtask instructions, the Harness VLA
framework~\cite{zhang2026harnessvla} applied to OpenWAM, and
GPT-as-Policy~\cite{galbot2026astra} (Appendix~\ref{supp:baselines}). Finally,
we include the six robot foundation models evaluated with the
benchmark~\cite{liu2026liberorecover}.

\subsection{\toolname{}-Zero}
\label{sec:rq1}

\toolname{}-Zero improves recovery on two WAMs without retraining, matches oracle guidance, and outperforms both agent-centric systems and RFM baselines.

\paragraph{Main results.}
\toolname{}-Zero substantially improves recovery on both WAMs
(Table~\ref{tab:main}). On OpenWAM, success rises from 52.2\% to 67.0\%
(+14.8 pp; $p<10^{-50}$, paired sign test), with gains of 13.5, 23.4, and
6.0 pp on Spatial, Object, and Goal. Without changing the policy weights,
editing the imagination thus recovers, on net, almost a third of the
episodes that OpenWAM fails on its own. On Cosmos, the same agent needs only
an adapter for its 16-step action horizon and frame layout, and the gain is
even larger: success rises from 42.7\% to 61.4\% (+18.7 pp; $p<10^{-90}$),
with gains of 18.9, 29.0, and 2.4 pp on the three suites.

\looseness=-1 \toolname{}-Zero performs on par with oracle guidance, so the remaining
failures lie in execution rather than in the agent's decisions. Oracle
guidance reaches 66.4\% on OpenWAM, and its difference from \toolname{}-Zero
is not significant ($p=0.44$). Yet the oracle raises Goal only to 36.4\%,
although it guides the WAM with demonstration images throughout execution,
and both WAMs gain most on Object and least on Goal. On many Goal tasks, the
WAM cannot carry out the plan even when the plan is right. \toolname{}-Tune
targets this execution limit (Section~\ref{sec:rq2}).

\paragraph{Comparison with other systems.}
\label{sec:cost}
\looseness=-1 \toolname{}-Zero outperforms systems that give the agent a larger role while
using far fewer tokens (Table~\ref{tab:agents}). Under the same
inference-time budget, OpenWAM + Harness, GPT-as-Policy, and $\pi_{0.5}$ with
ground-truth subtasks reach 47.3\%, 23.5\%, and 45.5\%, whereas
\toolname{}-Zero reaches 67.0\% and leads on every suite. It uses a median of
30.2k tokens per episode, about 43 and 333 times fewer than OpenWAM + Harness
(1.30M) and GPT-as-Policy (10.06M), because the agent makes a median of seven calls per episode and writes only a few waypoints instead of actions (Table~\ref{tab:agent_requests}).

\toolname{} also exceeds every robot foundation model reported with the
benchmark (Table~\ref{tab:published} in the appendix). For these six policies, including two
WAMs, success falls quickly with difficulty, from at most 56.9\% at the
easiest level to at most 12.4\% at the hardest. Since an average over levels
cannot exceed the best level, none of them reaches 57\% overall, well below
\toolname{}-Zero (67.0\%) and \toolname{}-Tune (71.8\%).

\subsection{\toolname{}-Tune}
\label{sec:rq2}

Post-training and guidance are complementary: post-training improves
execution, guidance improves decisions, and \toolname{}-Tune combines them on
the full benchmark and on hard failures while keeping standard-task skills.

\paragraph{Post-training and selective guidance.}
\label{sec:gate_analysis}
Combining post-training with gated guidance gives the best non-privileged
result (Table~\ref{tab:main}, third block). \toolname{}-Tune reaches 71.8\%,
19.6 pp above the original OpenWAM, compared with 67.0\% for guidance alone
and 68.5\% for post-training alone. The largest change is on Goal, where execution limited \toolname{}-Zero: \toolname{}-Tune nearly doubles it,
from 28.2\% to 55.4\%.

The gain from post-training comes from the data that \toolname{} generates.
Naive post-training reaches 50.1\%, slightly below the original 52.2\%,
because Spatial drops by 11.9 pp while Object and Goal improve. OpenWAM$^{*}$
reaches 68.5\%, 18.4 pp above naive post-training, with gains on every suite,
so the generated data teach recovery without the losses that the released
recovery demonstrations cause.

The task gate keeps guidance only where it still helps. Guidance on top of
OpenWAM$^{*}$ raises the overall rate to 70.5\% but lowers Goal from 55.4\% to
50.4\%, because the post-trained WAM already solves some of these tasks on its
own and an edit there can only interfere. The gate leaves those tasks to the
WAM and reaches 71.8\%, within two points of oracle guidance on OpenWAM$^{*}$
(73.7\%). On the episodes held out from gate calibration, \toolname{}-Tune
reaches 71.6\% against 68.6\% for OpenWAM$^{*}$ alone ($p<10^{-7}$).

\begin{table}[!t]
  \centering\small
  \setlength{\tabcolsep}{4pt}
  \caption{Guidance gains across WAMs on the calibration split (success rate in
\%). Oracle guidance uses privileged information, and a dash marks a setting
we did not run.}
  \label{tab:coupling}
  \begin{tabular*}{\linewidth}{@{\extracolsep{\fill}}lccc@{}}
    \toprule
    WAM & No guidance & \toolname{}-Zero & Oracle \\
    \midrule
    OpenWAM & 52.7 & 66.3 & 69.3 \\
    Naive post-training & 50.6 & 54.5 & -- \\
    OpenWAM$^{*}$ & 67.4 & 69.7 & 73.5 \\
    Cosmos & 40.5 & 61.0 & -- \\
    \bottomrule
  \end{tabular*}
\end{table}

Post-training also determines how much room is left for guidance
(Table~\ref{tab:coupling}). On the calibration split, guidance adds 13.6 pp
to the original OpenWAM and 20.5 pp to Cosmos, but only 3.9 pp to the naively
post-trained WAM, whose degraded skills leave little for an edit to build on.
It adds only 2.3 pp to OpenWAM$^{*}$, which already recovers much more on its
own; this is why \toolname{}-Tune applies guidance on a per-task basis through the gate.

\begin{figure}[!t]
  \centering
  \includegraphics[width=\linewidth]{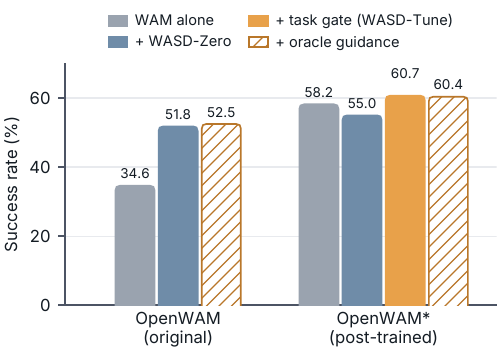}
  \caption{Recovery success on the hard set, where guidance and post-training
remain complementary. The hard set gathers LIBERO-Recover failures that need
both correct decisions and precise execution, such as choosing among
look-alike objects, placing into containers or onto plates, and precise
grasps. Hatched bars are oracle guidance, which uses privileged information.}
  \label{fig:hard}
\end{figure}

\paragraph{Hard recovery.}
\looseness=-1 Guidance and post-training remain complementary on the hardest failures
(Figure~\ref{fig:hard}). Benchmark averages mix easy and hard failure states,
so we also evaluate a hard set of failures that need both correct decisions and precise execution (Appendix~\ref{supp:protocol}). On the original OpenWAM, guidance raises success from
34.6\% to 51.8\%, on par with oracle guidance (52.5\%), so the agent decides
as well as the oracle even here. Yet the oracle still leaves nearly half of
these episodes unrecovered, and post-training, which targets execution, gives
the largest single gain, to 58.2\%. As on the full benchmark, ungated guidance lowers success to 55.0\%, while the gate avoids this drop
and reaches 60.7\%, matching oracle guidance on the post-trained WAM
(60.4\%).

\begin{table}[t]
  \centering\small
  \caption{Retention of standard-task skills (success rate in \%). Each model is
evaluated on standard LIBERO suites, which start from clean initial states
rather than failure states. Naive post-training uses the data mixture shown in
Figure~\ref{fig:data_mixture}(b).}
  \label{tab:retention}
  \begin{tabular*}{\linewidth}{@{\extracolsep{\fill}}lccc@{}}
    \toprule
    Model & Spatial & Object & Goal \\
    \midrule
    OpenWAM & 99.0 & 100.0 & 99.0 \\
    Naive post-training & 92.0 & 95.0 & 72.0 \\
    OpenWAM$^{*}$ & 99.0 & 99.0 & 88.0 \\
    \bottomrule
  \end{tabular*}
\end{table}

\paragraph{Retention of standard-task skills.}
Our post-training keeps standard-task skills far better than naive
post-training (Table~\ref{tab:retention}). Recovery post-training should not
cost the WAM what it already does well, so we also evaluate each model on
three standard LIBERO suites, which start from clean initial states.
OpenWAM$^{*}$ keeps Spatial and Object at 99.0\% and reaches 88.0\% on Goal,
whereas naive post-training drops to 92.0\%, 95.0\%, and 72.0\%.

\subsection{Design Analysis and Ablations}
\label{sec:rq3}
\label{sec:observations}

\looseness=-1 This section explains why \toolname{}-Zero works: whether the imagination is an effective interface, when the agent should intervene, and what each component contributes.

\begin{figure}[t]
  \centering
  \includegraphics[width=.90\linewidth]{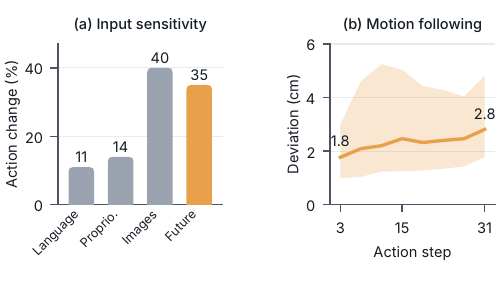}
  \caption{The imagined future steers the WAM's actions, and the robot follows
  what is written into it. (a) Share of the change in the predicted action
  chunk when one input group of the WAM is replaced by values from another
  state. (b) Distance between executed and written end-effector positions
  along a 32-step chunk after a corrective route is written (median and
  interquartile range; post-trained OpenWAM with \toolname{}-Zero guidance).}
  \label{fig:interface}
\end{figure}

\paragraph{Why write into imagination?}
\label{sec:interface}
\looseness=-1 The imagined future strongly steers the WAM's actions, and the robot closely
follows what is written into it (Figure~\ref{fig:interface}). To measure how strongly each input steers the actions, we take recovery
failure states, replace one group of WAM inputs at a time with values from
another state, and record how much the predicted action chunk changes.
Language accounts for 11\% of the change,
proprioception for 14\%, the current images for 40\%, and the future latents
for 35\% (Figure~\ref{fig:interface}a). The imagined future is thus a strong
lever on the actions that leaves the current observation untouched, whereas
language barely moves them. To measure following, we compare the robot's executed end-effector positions
with the written ones along each edited chunk. The median deviation stays below 3\,cm over the 32-step chunk (Figure~\ref{fig:interface}b;
further details in Appendix~\ref{supp:design-analysis}). The imagination therefore both drives action
generation and specifies motion that the robot can execute.

\begin{figure}[t]
  \centering
  \includegraphics[width=.90\linewidth]{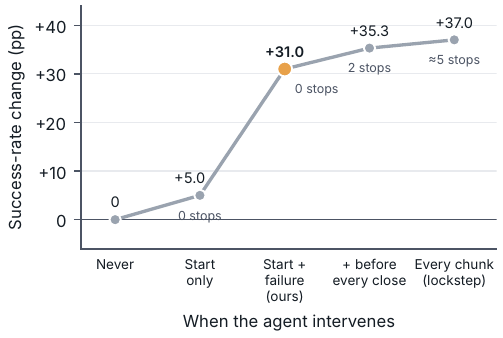}
  \caption{Intervening at the start and after failures gives most of the gain
  of denser schedules with far fewer stops. Each schedule's change in success
  rate is measured against never intervening (48.3\%) on two tasks. The orange
  point is our schedule. Stop counts are per successful episode.}
  \label{fig:intervention-timing}
\end{figure}

\paragraph{Intervention timing.}
\looseness=-1 Intervening before the first action and after failures captures most of the
gain of denser schedules while rarely stopping the robot
(Figure~\ref{fig:intervention-timing}). On two tasks, we compare four
schedules with never intervening, which succeeds in 48.3\% of episodes.
Intervening only before the first action adds 5.0 pp, and adding
failure-triggered interventions, our schedule, adds 31.0 pp in total and
reaches 79.3\%. Denser schedules that intervene before every gripper close or
at every chunk add only 4.3 and 6.0 pp more, at the cost of two to five extra
stops per successful episode, whereas ours rarely stops the robot after the
first action. The edits themselves are sparse as well. On OpenWAM, the median
\toolname{}-Zero episode receives a single rewrite, two thirds of recovered
episodes need exactly one, and 81.3\% receive at most one after execution
starts.

\begin{figure}[!t]
  \centering
  \includegraphics[width=\linewidth]{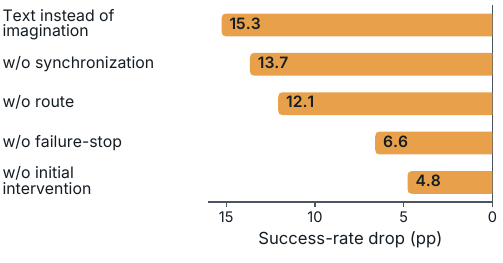}
  \caption{Every ablated component of \toolname{}-Zero contributes
  significantly. Bars show the drop in success rate (pp) on paired episodes
  when one component is changed at a time; all five drops remain significant
  after Holm correction.}
  \label{fig:ablations}
\end{figure}

\paragraph{Ablations.}\looseness=-1
\label{sec:ablations}
Every ablated component contributes significantly, and the two largest drops
come from the two choices at the heart of the method
(Figure~\ref{fig:ablations}). We change one component at a time and compare
with \toolname{}-Zero on paired episodes. Passing the agent's correction as a
one-chunk text instruction instead of an imagination edit costs 15.3 pp, and
letting execution continue while the agent reasons costs 13.7 pp. Writing
only stop-and-close edits without routes costs 12.1 pp, and removing the
failure-triggered or the initial intervention costs 6.6 and 4.8 pp. All five
drops remain significant after Holm correction. The two largest confirm the
core design: write the correction into the imagination rather than into
language, and keep the agent synchronized with execution. The remaining switches change success by at most 2.3 pp and are not significant (Appendix~\ref{supp:ablations}, Table~\ref{tab:supp_ablation}).

\subsection{Real-Robot Deployment}
\label{sec:real_robot}
\begin{figure}[t]
  \centering
  \includegraphics[width=\linewidth]{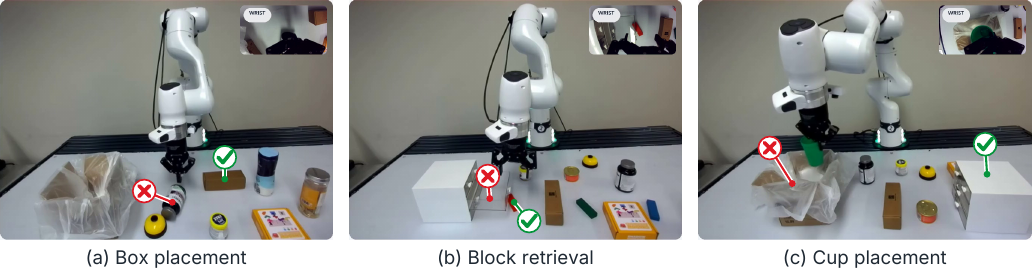}
  \caption{Initial scenes of the three real-robot tasks, each built around a
tempting mistake. Green checks mark the requested object or placement target,
and red crosses mark the wrong choices that each scene invites.}
  \label{fig:real_robot_demo}
\end{figure}

\begin{table}[!t]
  \centering\small
  \caption{Real-robot recovery on a Franka Research 3 arm (successes out of 20
trials per task). Both methods use the same WAM weights.}
  \label{tab:real_robot}
  \begin{tabular*}{\linewidth}{@{\extracolsep{\fill}}lcc@{}}
    \toprule
    Task & WAM alone & \toolname{}-Zero \\
    \midrule
    Box placement   & 4/20 & \textbf{16/20} \\
    Block retrieval & 3/20 & \textbf{15/20} \\
    Cup placement   & 2/20 & \textbf{17/20} \\
    \midrule
    Overall         & 9/60 & \textbf{48/60} \\
    \bottomrule
  \end{tabular*}
\end{table}

\toolname{}-Zero transfers to a physical robot and raises success from 9 to
48 of 60 trials (Table~\ref{tab:real_robot}). Moving to the real robot only
changes how edits are drawn. The setup is a Franka Research 3 arm with a
parallel-jaw gripper, a fixed exterior camera, and a wrist camera (Appendix~\ref{supp:real_robot}). The WAM is
the released single-arm Franka OpenWAM checkpoint, adapted to our bench with
teleoperated demonstrations of the three tasks, and the WAM alone and
\toolname{}-Zero share these weights exactly, so guidance adds no training.
The agent, its decisions, and its schedule are the same as in simulation, and
an image-editing model (Gemini 3.1 Flash) draws each edit into current
camera frames to form eight future frames of a chunk, which are encoded
and pinned as in Section~\ref{sec:imagination-editing}.

\looseness=-1 The three tasks test correcting the grasped object or placement goal
(Figure~\ref{fig:real_robot_demo}; task descriptions in
Appendix~\ref{supp:real_robot}). Each task uses five fixed layouts and 20 trials per method, alternating
the two methods on the same layout, and outcomes are judged from the final
camera frames without the method label. \toolname{}-Zero improves each task
by 12 to 15 successes. These are decision errors that a fast policy cannot fix by itself, and a single edit of the imagination redirects the WAM to the right object or goal. Figure~\ref{fig:supp_gallery} in Appendix~\ref{supp:gallery} shows example recoveries in simulation and on the real robot.

\section{Conclusion}
\label{sec:conclusion}

\toolname{} connects a reasoning agent and a fast robot policy through the
imagined future of a world action model. The agent inspects and corrects this future, and the WAM, closely following its own imagination, turns the edit into motion. Without training, \toolname{}-Zero
performs on par with oracle guidance on OpenWAM, transfers to Cosmos, and uses
a small fraction of the tokens of agent-controlled systems. With post-training
on its own guided successes, \toolname{}-Tune reaches 71.8\% on
LIBERO-Recover, and on a real Franka arm, \toolname{}-Zero raises success
from 9/60 to 48/60.  Requiring only read and write access to the imagined future, \toolname{} can extend to stronger WAMs.
Future work could explore distilling rewritten imagination into the WAM itself.

\end{newcontent}
\clearpage
\section*{LLM Usage Statement}

Beyond the agent in our method (GPT-6), we used Claude and ChatGPT (Codex)
only to polish the writing and to assist with coding.

{
    \small
    \bibliographystyle{ieeenat_fullname_citeorder}
    \bibliography{wasd_references}

@inproceedings{wortsman2022wiseft,
  title = {Robust Fine-Tuning of Zero-Shot Models},
  author = {Wortsman, Mitchell and Ilharco, Gabriel and Kim, Jong Wook and others},
  booktitle = {Proceedings of the IEEE/CVF Conference on Computer Vision and Pattern Recognition},
  pages = {7959--7971},
  year = {2022}
}

@inproceedings{wortsman2022soups,
  title = {Model soups: averaging weights of multiple fine-tuned models improves accuracy without increasing inference time},
  author = {Wortsman, Mitchell and Ilharco, Gabriel and Gadre, Samir Ya and others},
  booktitle = {Proceedings of the 39th International Conference on Machine Learning},
  pages = {23965--23998},
  year = {2022}
}

@inproceedings{yuan2026fastwam,
  title = {{Fast-WAM: Do World Action Models Need Test-time Future Imagination?}},
  author = {Yuan, Tianyuan and
    Dong, Zibin and
    Liu, Yicheng and
    Zhao, Hang},
  booktitle = {Advances in Neural Information Processing Systems},
  year = {2026}
}

@article{huang2026synctwin,
  title = {{SyncTwin}: Fast Digital Twin Construction and Synchronization for Safe Robotic Manipulation},
  author = {Huang, Ruopeng and Yang, Boyu and Gui, Wenlong and Morgan, Jeremy and B{\i}y{\i}k, Erdem and Li, Jiachen},
  journal = {IEEE Robotics and Automation Letters},
  year = {2026}
}

@inproceedings{ye2026dreamzero,
  title = {{World Action Models are Zero-shot Policies}},
  author = {Ye, Seonghyeon and Ge, Yunhao and Zheng, Kaiyuan and others},
  booktitle = {10th Annual Conference on Robot Learning},
  year = {2026}
}

@article{zhou2026zerowam,
  title = {{Zero-WAM: In-Context World-Action Modeling from Human Videos for Open-Ended Task Generalization}},
  author = {Zhou, Jiaming and Zhang, Qihang and Xu, Gangwei and others},
  journal = {arXiv preprint arXiv:2608.26103},
  year = {2026}
}

@article{zhang2026harnessvla,
  title = {{Harness VLA: Steering Frozen VLAs into Reliable Manipulation Primitives via Memory-Guided Agents}},
  author = {Zhang, Yixian and Zhang, Huanming and Gao, Feng and others},
  journal = {arXiv preprint arXiv:2607.08448},
  year = {2026}
}

@inproceedings{liu2023reflect,
  title = {{REFLECT: Summarizing Robot Experiences for Failure Explanation and Correction}},
  author = {Liu, Zeyi and
    Bahety, Arpit and
    Song, Shuran},
  booktitle = {Proceedings of The 7th Conference on Robot Learning},
  pages = {3468--3484},
  year = {2023}
}

@inproceedings{gong2026hierarchicalresidual,
  title = {Hierarchical Residual Policy Learning for Real-World Mobile Manipulation with Sparse Human Guidance},
  author = {Gong, Zhefei and Jiang, Hefeifei and Wang, Zehao and Li, Jiachen},
  booktitle = {Conference on Robot Learning (CoRL)},
  year = {2026}
}

@article{liu2026recova,
  title = {{Recova: Agent-Guided Failure Recovery for Autonomous Robotic Manipulation}},
  author = {Liu, Isabella and Cheng, An-Chieh and Bjorck, Johan and others},
  journal = {arXiv preprint arXiv:2610.01178},
  year = {2026}
}

@article{li2026spotter,
  title = {{Spotter: Let the Embodied Model Lead, and the VLM Reflect for It}},
  author = {Li, Long and Zhao, Qichao and Yang, Yue and others},
  journal = {arXiv preprint arXiv:2609.36808},
  year = {2026}
}

@inproceedings{gao2025guides,
  title = {{GUIDES}: Guidance Using Instructor-Distilled Embeddings for Pre-Trained Robot Policy Enhancement},
  author = {Gao, Minquan and Li, Xinyi and Yan, Qing and Sun, Xiaojian and Zhang, Xiaopan and Huang, Chien-Ming and Li, Jiachen},
  booktitle = {2026 IEEE International Conference on Robotics and Automation (ICRA)},
  year = {2026},
  pages = {14679--14686},
  doi = {10.1109/ICRA57385.2026.11697343}
}

@inproceedings{liu2026vls,
  title = {{VLS: Steering Pretrained Robot Policies via Vision--Language Models}},
  author = {Liu, Shuo and Singh, Ishneet Sukhvinder and Xu, Yiqing and others},
  booktitle = {10th Annual Conference on Robot Learning},
  year = {2026}
}

@inproceedings{liu2026pacer,
  title = {{PACER}: Process-Aware {VLA} Policy Learning from Human Corrections for Robotic Disassembly},
  author = {Liu, Chang and Tian, Sibo and Gong, Litian and Fan, Zhiwen and Li, Jiachen and Liang, Xiao and Zheng, Minghui},
  booktitle = {Conference on Robot Learning (CoRL)},
  year = {2026}
}

@inproceedings{yan2025rdd,
  title = {{RDD}: Retrieval-Based Demonstration Decomposer for Planner Alignment in Long-Horizon Tasks},
  author = {Yan, Mingxuan and Wang, Yuping and Liu, Zechun and Li, Jiachen},
  booktitle = {Proceedings of the 39th Annual Conference on Neural Information Processing Systems (NeurIPS)},
  year = {2025}
}

@article{liu2026liberorecover,
  title = {{LIBERO-RECOVER: Beyond Task Success Towards Failure Recovery in Robotic Manipulation Models}},
  author = {Liu, Lin and Bao, Zhicheng and Zhang, Lu and others},
  journal = {arXiv preprint arXiv:2609.05178},
  year = {2026}
}

@inproceedings{chen2026resteer,
  title = {{ReSteer: Quantifying and Refining the Steerability of Multitask Robot Policies}},
  author = {Chen, Zhenyang and Tian, Alan and Wang, Liquan and others},
  booktitle = {Proceedings of Robotics: Science and Systems},
  year = {2026}
}

@inproceedings{li2025confinedvla,
  title = {{VLAs Are Confined yet Capable of Generalizing to Novel Tasks}},
  author = {Li, Quanyi},
  booktitle = {Proceedings of the Thirty-Fifth International Joint Conference on Artificial Intelligence},
  pages = {7583--7591},
  year = {2026}
}

@inproceedings{lian2026langforce,
  title = {{LangForce: Bayesian Decomposition of Vision Language Action Models via Latent Action Queries}},
  author = {Lian, Shijie and Yu, Bin and Lin, Xiaopeng and others},
  booktitle = {Proceedings of the 43rd International Conference on Machine Learning},
  volume = {306},
  pages = {72977--72996},
  year = {2026}
}

@inproceedings{fang2026visionoverrideslanguage,
  title = {{When Vision Overrides Language: Evaluating and Mitigating Counterfactual Failures in VLAs}},
  author = {Fang, Yu and Feng, Yuchun and Jing, Dong and others},
  booktitle = {10th Annual Conference on Robot Learning},
  year = {2026}
}

@article{li2026touchscale,
  title = {{TouchScale: 500 Hours of Human Vision and Touch for Visual-Tactile Learning}},
  author = {Li, Dayou and Wang, Hao and Yang, Qianqian and Zhu, Zihao and Fang, Haoquan and Zeng, Ziyao and Han, Yan and Wang, Zihan and Wang, Yan and Huang, Baoru and Wang, Dilin and Shimada, Kenji and Luo, Yiyue and Li, Manling and Lv, Teresa and Mukadam, Mustafa and Ranjan, Rakesh and Zhang, Ruohan and He, Qi and Liu, Changliu and Chen, Xu and Pavone, Marco and Liu, Bangya and Li, Jiachen and Tomizuka, Masayoshi and Fan, Zhiwen},
  journal = {arXiv preprint arXiv:2610.10288},
  year = {2026},
  eprint = {2610.10288},
  archivePrefix = {arXiv},
  doi = {10.48550/arXiv.2610.10288},
  url = {https://arxiv.org/abs/2610.10288}
}

@article{shan2026physicalinteraction,
  title = {{Learning Physical Interaction: A Survey of Tactile- and Force-aware Robot Learning}},
  author = {Shan, Shilin and Zhou, Chuhao and Wang, Ruize and Chen, Xinyan and Chen, Xiangyu and Zhou, Xinyu and Ma, Boyu and Hu, Iris Yuxuan and Li, Jingliang and Hu, Celeste Yuxuan and Li, Geng and Chen, Guohao and Zhu, Tianrui and Li, Zhe and Ze, Yanjie and Geng, Haoran and Dou, Zhiyang and Bi, Jianxin and Liu, Yuejiang and Zhou, Jianshu and Li, Jiachen and Liang, Paul and Harada, Tatsuya and Katzschmann, Robert and Soh, Harold and Li, Na and Johns, Edward and Kragic, Danica and Peters, Jan and Matusik, Wojciech and Tomizuka, Masayoshi and Malik, Jitendra and Yang, Jianfei},
  journal = {arXiv preprint arXiv:2608.07558},
  year = {2026},
  eprint = {2608.07558},
  archivePrefix = {arXiv},
  doi = {10.48550/arXiv.2608.07558},
  url = {https://arxiv.org/abs/2608.07558}
}

@article{chou2026vflash,
  title = {{VFlash: Fast, Accurate Visual Planning via Flash Primitive Decoding}},
  author = {Chou, Yu-Cheng and Wang, Shihao and Huang, Jin and others},
  journal = {arXiv preprint arXiv:2611.08449},
  year = {2026}
}

@inproceedings{kim2026cosmospolicy,
  title = {{Cosmos Policy: Fine-Tuning Video Models for Visuomotor Control and Planning}},
  author = {Kim, Moo Jin and Gao, Yihuai and Lin, Tsung-Yi and others},
  booktitle = {The Fourteenth International Conference on Learning Representations},
  year = {2026}
}

@inproceedings{liu2023libero,
  title = {{LIBERO: Benchmarking Knowledge Transfer for Lifelong Robot Learning}},
  author = {Liu, Bo and Zhu, Yifeng and Gao, Chongkai and others},
  booktitle = {Advances in Neural Information Processing Systems},
  volume = {36},
  pages = {44776--44791},
  year = {2023}
}

@article{shen2026wamsurvey,
  title = {{World Action Models: A Survey}},
  author = {Shen, Qiuhong and Zhang, Shihua and Liao, Yue and others},
  journal = {arXiv preprint arXiv:2606.20781},
  year = {2026}
}

@inproceedings{du2023unipi,
  title = {{Learning Universal Policies via Text-Guided Video Generation}},
  author = {Du, Yilun and Yang, Sherry and Dai, Bo and others},
  booktitle = {Advances in Neural Information Processing Systems},
  volume = {36},
  pages = {9156--9172},
  year = {2023}
}

@inproceedings{black2023susie,
  title = {{Zero-Shot Robotic Manipulation with Pre-Trained Image-Editing Diffusion Models}},
  author = {Black, Kevin and Nakamoto, Mitsuhiko and Atreya, Pranav and others},
  booktitle = {The Twelfth International Conference on Learning Representations},
  year = {2024}
}

@inproceedings{zhu2025uwm,
  title = {{Unified World Models: Coupling Video and Action Diffusion for Pretraining on Large Robotic Datasets}},
  author = {Zhu, Chuning and Yu, Raymond and Feng, Siyuan and others},
  booktitle = {Proceedings of Robotics: Science and Systems},
  year = {2025}
}

@article{wang2026openwam,
  title = {{OpenWAM: An Open, Modular Exploration Towards Systematic World-Action Model Pretraining}},
  author = {Wang, Yuran and Huang, Siqiao and Li, Mingleyang and others},
  journal = {arXiv preprint arXiv:2609.07398},
  year = {2026}
}

@inproceedings{hu2024vpp,
  title = {{Video Prediction Policy: A Generalist Robot Policy with Predictive Visual Representations}},
  author = {Hu, Yucheng and Guo, Yanjiang and Wang, Pengchao and others},
  booktitle = {Proceedings of the 42nd International Conference on Machine Learning},
  pages = {24328--24346},
  year = {2025}
}

@article{qin2026favor,
  title = {{Future Anchored Verification and Online Recovery for World Action Models}},
  author = {Qin, Zhibin and
    Tan, Zhenxiong and
    Wang, Xinchao},
  journal = {arXiv preprint arXiv:2610.06280},
  year = {2026}
}

@article{gong2026vigar,
  title = {{Rethinking World-Action Model for Compositional and In-Context Robotic Manipulation}},
  author = {Gong, Shukai and Zhai, Xuanran and Zhang, Yintianrun and others},
  journal = {arXiv preprint arXiv:2610.02368},
  year = {2026}
}

@article{kim2026cag,
  title = {{Completion Aware Guidance for World Action Models}},
  author = {Kim, Seungyeon and Lee, Junhoo and Kim, Baekseung and others},
  journal = {arXiv preprint arXiv:2610.01559},
  year = {2026}
}

@inproceedings{shin2026b2ff,
  title = {{Back to the Familiar Future: Failure Recovery for VLA Policies via Pre-Imagined Milestone Selection}},
  author = {Shin, Suyeon and Kim, Juwon and Park, Hyeonbin and others},
  booktitle = {10th Annual Conference on Robot Learning},
  year = {2026}
}

@inproceedings{fei2025liberoplus,
  title = {{LIBERO-Plus: A Progressive Robustness Benchmark for Visual-Language-Action Models}},
  author = {Fei, Senyu and Wang, Siyin and Shi, Junhao and others},
  booktitle = {Proceedings of the IEEE/CVF Conference on Computer Vision and Pattern Recognition},
  pages = {38574--38583},
  year = {2026}
}

@inproceedings{duan2024aha,
  title = {{AHA: A Vision-Language-Model for Detecting and Reasoning Over Failures in Robotic Manipulation}},
  author = {Duan, Jiafei and Pumacay, Wilbert and Kumar, Nishanth and others},
  booktitle = {The Thirteenth International Conference on Learning Representations},
  year = {2025}
}

@inproceedings{shi2024yay,
  title = {{Yell At Your Robot: Improving On-the-Fly from Language Corrections}},
  author = {Shi, Lucy Xiaoyang and Hu, Zheyuan and Zhao, Tony Z. and others},
  booktitle = {Proceedings of Robotics: Science and Systems},
  year = {2024}
}

@inproceedings{lin2025failsafe,
  title = {{FailSafe: Reasoning and Recovery from Failures in Vision-Language-Action Models}},
  author = {Lin, Zijun and Duan, Jiafei and Fang, Haoquan and others},
  booktitle = {2026 IEEE/RSJ International Conference on Intelligent Robots and Systems (IROS)},
  year = {2026}
}

@article{hu2025rac,
  title = {{RaC: Robot Learning for Long-Horizon Tasks by Scaling Recovery and Correction}},
  author = {Hu, Zheyuan and Wu, Robyn and Enock, Naveen and others},
  journal = {IEEE Transactions on Robotics},
  volume = {42},
  pages = {2843--2860},
  year = {2026}
}

@article{teng2026agenticteacher,
  title = {{Agentic-Teacher: An Agentic Data Engine for Failure-Driven VLA Post-Training}},
  author = {Teng, Gongyue and Xie, Yuqing and Zhang, Yixian and others},
  journal = {arXiv preprint arXiv:2611.17394},
  year = {2026}
}

@techreport{yang2026astranomy,
  title = {{Astranomy: An Empirical Study of GPT-6 Astra as a Native Robot Policy}},
  author = {Yang, Jenai Xuning and
    Khetan, Ashna and
    Zhang, Shun},
  institution = {NVIDIA},
  year = {2026},
  url = {https://research.nvidia.com/labs/srl/projects/astranomy/}
}

@article{sera2026,
  title = {{From VLM Planners to Robotic Agents: Self-Evolving Harnesses for History-Dependent Manipulation}},
  author = {Du, Tingwen and Guo, Haoyu and Zhang, Hanxue and others},
  journal = {arXiv preprint arXiv:2610.29560},
  year = {2026}
}

@article{jiang2026arwam,
  title = {{AR-WAM: A Visual-Conditioned Agent-Ready World Action Model for Robotic Manipulation}},
  author = {Jiang, Yicheng and Gan, Zesen and Wang, Xiaobo and others},
  journal = {arXiv preprint arXiv:2609.23578},
  year = {2026}
}

@techreport{nvidia2026gr00t2,
  title = {{GR00T 2: Scaling Robot Foundation Models for Generalization, Dexterity, and Adaptation}},
  author = {{NVIDIA et al.}},
  institution = {NVIDIA},
  type = {Whitepaper},
  year = {2026},
  url = {https://research.nvidia.com/labs/gear/gr00t-2/assets/gr00t2_whitepaper.pdf}
}

@article{wang2026acebrain,
  title = {{ACE-Brain-0.6: Scaling Spatial Grounding for Physical Foundation Models}},
  author = {Wang, Yinhe and Tao, Tao and He, Zexin and others},
  journal = {arXiv preprint arXiv:2610.27040},
  year = {2026}
}

@article{wang2026justrua,
  title = {{JustRUA: A Controlled Study of GPT-6 Robot-Use Agents}},
  author = {Wang, Zefan and Dang, Yufan and Shi, Xuanwei and others},
  journal = {arXiv preprint arXiv:2611.16009},
  year = {2026}
}

@article{galbot2026astra,
  title = {{Systematically Exploring the Capabilities of GPT-6 Astra as Embodied Policies}},
  author = {{Galbot Team} and Chen, Xuchuan and Cheng, Xiaoqian and others},
  journal = {arXiv preprint arXiv:2609.38537},
  year = {2026}
}

@article{chen2026robodojo,
  title = {{RoboDojo}: A Unified Sim-and-Real Benchmark for Comprehensive Evaluation of Generalist Robot Manipulation Policies},
  author = {Chen, Tianxing and Chen, Yue and Li, Zixuan and others},
  journal = {arXiv preprint arXiv:2607.04434},
  year = {2026}
}

@inproceedings{chen2026robotwin2,
  title = {{RoboTwin 2.0}: A Scalable Data Generator and Benchmark with Strong Domain Randomization for Robust Bimanual Robotic Manipulation},
  author = {Chen, Tianxing and Chen, Zanxin and Chen, Baijun and others},
  booktitle = {Proceedings of the 43rd International Conference on Machine Learning},
  volume = {306},
  pages = {13673--13699},
  year = {2026}
}

@article{li2026solve,
  title = {{SOLVE}: Sparse, Ordered Keyposes Make {LLM} Agents Versatile and Efficient Robot Manipulator},
  author = {Li, Xiang and Zhou, Hongyu and Li, Ya-Li and others},
  journal = {arXiv preprint arXiv:2611.34750},
  year = {2026}
}

@article{gao2026hexashell,
  title = {{HexaShell}: A Universal Harness for Robot Coding Agents in Simulation and the Real World},
  author = {Gao, Hongcheng and Zeng, Jianshu and Zhou, Alex and others},
  journal = {arXiv preprint arXiv:2610.23479},
  year = {2026}
}

@article{lin2026resync,
  title = {{ReSync: Re-Aligning the Two Clocks of Asynchronous World-Action Models}},
  author = {Lin, Xi and Zhang, Feihong and Shi, Yulong and others},
  journal = {arXiv preprint arXiv:2609.33944},
  year = {2026},
  eprint = {2609.33944},
  archivePrefix = {arXiv},
  doi = {10.48550/arXiv.2609.33944},
  url = {https://arxiv.org/abs/2609.33944}
}

@article{zhang2026utilitywam,
  title = {{Utility-WAM: Correcting Future-Induced Action Changes}},
  author = {Zhang, Feihong and Lin, Xi and Shi, Yulong and others},
  journal = {arXiv preprint arXiv:2610.39367},
  year = {2026},
  eprint = {2610.39367},
  archivePrefix = {arXiv},
  doi = {10.48550/arXiv.2610.39367},
  url = {https://arxiv.org/abs/2610.39367}
}

@inproceedings{wu2026dualanchoring,
  title = {{Dual-Anchoring: Addressing State Drift in Vision-Language Navigation}},
  author = {Wu, Kangyi and Li, Pengna and Lyu, Kailin and others},
  booktitle = {European Conference on Computer Vision},
  pages = {437--455},
  year = {2026}
}

@article{lin2026batnav,
  title = {{BAT-Nav: Belief-Based Arbitration and Termination via Remaining Discoverability in Multi-Goal Semantic Navigation}},
  author = {Lin, Xi and Wu, Kangyi and Li, Jiayi and others},
  journal = {arXiv preprint arXiv:2605.16932},
  year = {2026},
  eprint = {2605.16932},
  archivePrefix = {arXiv},
  doi = {10.48550/arXiv.2605.16932},
  url = {https://arxiv.org/abs/2605.16932}
}

@inproceedings{zhang2025lammap,
  title = {{LaMMA-P: Generalizable Multi-Agent Long-Horizon Task Allocation and Planning with LM-Driven PDDL Planner}},
  author = {Zhang, Xiaopan and Qin, Hao and Wang, Fuquan and others},
  booktitle = {Proceedings of the IEEE International Conference on Robotics and Automation},
  year = {2025}
}

@inproceedings{zhang2026commcp,
  title = {{CommCP: Efficient Multi-Agent Coordination via LLM-Based Communication with Conformal Prediction}},
  author = {Zhang, Xiaopan and Wang, Zejin and Li, Zhixu and others},
  booktitle = {Proceedings of the IEEE International Conference on Robotics and Automation},
  year = {2026},
  pages = {8613--8620}
}

@inproceedings{gong2026autofocusil,
  title = {{AutoFocus-IL: VLM-based Saliency Maps for Data-Efficient Visual Imitation Learning without Extra Human Annotations}},
  author = {Gong, Litian and Bahrani, Fatemeh and Zhou, Yutai and others},
  booktitle = {Proceedings of the IEEE International Conference on Robotics and Automation},
  year = {2026}
}

@inproceedings{wang2026drivemyway,
  title = {{Drive My Way: Preference Alignment of Vision-Language-Action Model for Personalized Driving}},
  author = {Wang, Zehao and Jiang, Huaide and Dong, Shuaiwu and others},
  booktitle = {Proceedings of the IEEE/CVF Conference on Computer Vision and Pattern Recognition},
  pages = {25204--25214},
  year = {2026}
}

@article{wang2025cmp,
  title = {{CMP: Cooperative Motion Prediction With Multi-Agent Communication}},
  author = {Wang, Zehao and Wang, Yuping and Wu, Zhuoyuan and others},
  journal = {IEEE Robotics and Automation Letters},
  volume = {10},
  number = {4},
  pages = {3876--3883},
  year = {2025}
}

@inproceedings{wang2026coopuq,
  title = {{CoopUQ: Robust Multi-Robot Social Navigation via Uncertainty-Aware Cooperative Forecasting}},
  author = {Zehao Wang and Jianpeng Yao and Yuping Wang and others},
  booktitle = {Conference on Robot Learning},
  year = {2026}
}

@inproceedings{li2026liberoperm,
  title = {{LIBERO-PeRM: Benchmarking Personalized Robotic Manipulation}},
  author = {Zhixu Li and Keqian Tang and Litian Gong and others},
  booktitle = {Advances in Neural Information Processing Systems, Datasets and Benchmarks Track},
  year = {2026}
}

@inproceedings{sun2026agentslastexam,
  title = {{Agents' Last Exam}},
  author = {Yiyou Sun and Xinyang Han and Weichen Zhang and others},
  booktitle = {Advances in Neural Information Processing Systems, Datasets and Benchmarks Track},
  year = {2026}
}

@article{lyu2026cognitivenav,
  title = {{From Instruction Following to Cognitive Navigation: A Survey on the Evolution of Vision-and-Language Navigation}},
  author = {Lyu, Kailin and Wu, Kangyi and Li, Pengna and others},
  journal = {Preprints.org},
  year = {2026},
  url = {https://www.preprints.org/manuscript/202606.2231}
}

@article{yan2026whatmatters,
  title = {{What Matters in Quality-Aware VLA Pretraining: A Benchmark and Empirical Study}},
  author = {Mingxuan Yan and Litian Gong and Dihong Huang and Zhixu Li and Tianyu Zhang and Wenqian Zhang and Hefeifei Jiang and Peihao Li and Jian Zhang and Mengfei Zhao and Yikai Tang and Hai Zhai and Zehao Wang and Ruijian Liang and Yanjia Huang and Lin Shao and Changliu Liu and Kaiyu Hang and Zhiwen Fan and Masayoshi Tomizuka and Jianfei Yang and Jiachen Li},
  journal = {arXiv preprint arXiv:2610.18869},
  year = {2026}
}
}
\clearpage

\ifincludesupplement
\appendix
\begin{newcontent}
\maketitlesupplementary
\setcounter{table}{0}
\setcounter{figure}{0}
\renewcommand{\thetable}{S\arabic{table}}
\renewcommand{\theHtable}{S\arabic{table}}
\renewcommand{\thefigure}{S\arabic{figure}}
\renewcommand{\theHfigure}{S\arabic{figure}}

\section{Evaluation Protocol}
\label{supp:protocol}

Tables, figures, equations, and references numbered without the prefix S
refer to the main paper. Every LIBERO-Recover episode starts from a failure state saved from a policy
rollout. These states range from a missed action that only needs a retry to a
displaced object or an obstruction that must be dealt with first; the robot
must still complete the original instruction. We follow the benchmark's official episode table: each start is run
ten times, five with the gripper closed and five with it open, with
$\pm2$\,cm uniform noise on the movable objects, environment seed 7, the
benchmark's own instruction, and a limit of 520 control steps at 20\,Hz after
a 20-step settle. Success is the environment's done signal. All methods on a
WAM run the same episodes, so every comparison is paired, and $p$-values are
exact two-sided sign tests over the episodes on which two methods disagree.
Because the ten trials of a start are correlated, we also resample whole
starts (10,000 bootstrap draws), and all three 95\% intervals exclude zero: the
gain of \toolname{}-Zero is $[12.5, 17.3]$\,pp on OpenWAM and
$[15.1, 22.4]$\,pp on Cosmos, and the gain of \toolname{}-Tune over
OpenWAM$^{*}$ on the held-out episodes is $[1.6, 4.5]$\,pp. Table~\ref{tab:supp_stats} breaks these and the other main comparisons
down by suite.

\begin{table*}[t]
  \centering\small
  \setlength{\tabcolsep}{5pt}
  \caption{Main comparisons with 95\% intervals from resampling whole starts. Entries are differences in pp (row minus reference) and follow from the rates in Table~\ref{tab:main}; the comparison of \toolname{}-Tune with OpenWAM$^{*}$ uses the episodes held out from gate calibration.}
  \label{tab:supp_stats}
  \begin{tabular*}{\textwidth}{@{\extracolsep{\fill}}llcccc@{}}
    \toprule
    Row & Reference & Recover-Spatial & Recover-Object & Recover-Goal & Recover-All \\
    \midrule
    OpenWAM + \toolname{}-Zero & OpenWAM & 13.5 [10.4, 16.8] & 23.4 [18.2, 28.8] & 6.0 [2.2, 10.0] & 14.8 [12.5, 17.3] \\
    Cosmos + \toolname{}-Zero & Cosmos & 18.9 [14.6, 23.3] & 29.0 [20.5, 37.8] & 2.4 [$-0.8$, 6.0] & 18.7 [15.1, 22.4] \\
    \midrule
    OpenWAM$^{*}$ & OpenWAM & 10.7 [7.2, 14.3] & 21.5 [14.8, 28.7] & 27.2 [20.2, 34.0] & 16.3 [13.4, 19.5] \\
    Naive post-training & OpenWAM & $-11.9$ [$-15.4$, $-8.3$] & 11.1 [4.4, 17.9] & 10.2 [3.2, 17.2] & $-2.1$ [$-5.3$, 1.2] \\
    \toolname{}-Tune & OpenWAM$^{*}$ & 4.2 [2.3, 6.3] & 2.2 [$-1.2$, 5.9] & 0.0 [0.0, 0.0] & 3.0 [1.6, 4.5] \\
    \bottomrule
  \end{tabular*}
\end{table*}

The calibration split takes one trial per start, alternating closed- and
open-gripper trials, and was fixed without looking at any outcome. Its rates
track the full benchmark, 52.7\% against 52.2\% for OpenWAM alone and 66.3\%
against 67.0\% with \toolname{}-Zero. The hard set of
Figure~\ref{fig:hard} holds 280 episodes from 45 starts. Its starts were
picked by failure type using only the outcomes of the unguided WAM and of
oracle guidance, never those of \toolname{}, and cover lying wine bottles,
look-alike bowls, objects placed into containers or onto plates, and grasps
that need fine positioning.

Runs on different machines are not bit-identical. Moving a configuration to
another machine flips 13 to 15\% of individual outcomes but leaves the totals in place: re-running 270
\toolname{}-Zero episodes of Table~\ref{tab:main} on our main cluster gives 204
successes against the original 198 ($p=0.46$), and the shared split of
Table~\ref{tab:agents} gives 67.8\% on its machine against 66.3\% on the main
cluster ($p=0.59$). On a fixed machine, re-running an unguided configuration
reproduces every episode step for step.

\section{Baselines}
\label{supp:baselines}

\begin{table*}[t]
  \centering\small
  \setlength{\tabcolsep}{3pt}
  \caption{Recovery success (\%) of six robot foundation models as reported
with LIBERO-Recover~\cite{liu2026liberorecover}. Results are given at the
benchmark's four difficulty levels, from retrying a failed action (L1) to
clearing an obstruction (L4), on the three suites we evaluate.}
  \label{tab:published}
  \begin{tabular*}{\textwidth}{@{\extracolsep{\fill}}lcccccccccccc@{}}
    \toprule
    & \multicolumn{4}{c}{Recover-Spatial} & \multicolumn{4}{c}{Recover-Object} & \multicolumn{4}{c}{Recover-Goal} \\
    \cmidrule(lr){2-5}\cmidrule(lr){6-9}\cmidrule(lr){10-13}
    Policy & L1 & L2 & L3 & L4 & L1 & L2 & L3 & L4 & L1 & L2 & L3 & L4 \\
    \midrule
    $\pi_0$ & 40.8 & 11.2 & 13.7 & 6.0 & 56.4 & 41.9 & 24.6 & 8.4 & 50.6 & 21.9 & 5.9 & 2.7 \\
    $\pi_0$-FAST & 29.3 & 13.1 & 6.9 & 3.2 & 49.2 & 41.7 & 35.2 & 12.2 & 56.9 & 25.8 & 5.6 & 0.0 \\
    GR00T-N1.5 & 7.4 & 13.2 & 7.3 & 3.4 & 47.9 & 26.8 & 30.6 & 1.8 & 51.9 & 41.8 & 5.8 & 0.0 \\
    OpenVLA-OFT & 40.8 & 12.1 & 12.8 & 8.6 & 56.4 & 41.9 & 25.1 & 7.9 & 56.9 & 30.8 & 8.9 & 3.9 \\
    Wan2-Policy & 16.7 & 3.6 & 11.8 & 12.4 & 9.3 & 33.1 & 20.1 & 0.0 & 34.4 & 20.8 & 4.2 & 2.9 \\
    Cosmos-Predict2-Policy & 7.4 & 4.4 & 14.2 & 0.0 & 10.8 & 24.5 & 8.5 & 0.0 & 30.7 & 19.4 & 5.7 & 0.0 \\
    \bottomrule
  \end{tabular*}
\end{table*}

Table~\ref{tab:published} reports the six RFM baselines from LIBERO-Recover across suites and difficulty levels.

Oracle guidance (\toolname{}-Zero-oracle) encodes images from successful
demonstrations into the future latents through the same imagination interface
as \toolname{}-Zero. This privileged reference guides the WAM throughout
execution, whereas \toolname{}-Zero pauses for the agent only before execution
and after a failure.

\looseness=-1 All agent-driven baselines use the same GPT-6 model and reasoning effort as
\toolname{} and pause the simulation while the agent reasons.
GPT-as-Policy~\cite{galbot2026astra} drives the arm directly: from the images,
robot state, instruction, and its own history, each generation outputs an
end-effector target within 5\,cm and 0.35\,rad of the current pose and a
gripper command, executed for 1 to 5 control steps. In
Harness~\cite{zhang2026harnessvla}, the agent completes the task by calling the
low-level policy, SAM~3 segmentation, and a read-only memory as tools. Both
are capped at 128 generations per episode. Harness runs its official implementation,
and GPT-as-Policy is adapted to the single Panda arm of LIBERO. We also ran an agent with no
learned policy at all, Agent + Executor. Each call picks a motion primitive and
its parameters, such as a grasp pixel, one of four gripper orientations, and a
placement pixel, which fixed primitives execute from the head and wrist images
and the gripper state. It reaches 23.9\% on the shared split of
Table~\ref{tab:agents}, against 67.8\% for \toolname{}-Zero: the agent's
reasoning recovers these states only when a WAM carries out the motion. Every
system in this comparison runs on the same episodes.

\section{Interface Analysis Details}
\label{supp:design-analysis}

A useful imagination interface must both influence action generation and
produce written trajectories that the robot follows. To measure how strongly each input steers the
actions, we take recovery failure states, replace one group of WAM inputs at
a time with values from another state, and record how much the predicted
action chunk changes.

To measure following, we compare the robot's
executed end-effector positions with the written ones along each edited
chunk. The median deviation stays below 3\,cm over the whole 32-step chunk,
from 1.8\,cm at step 3 to 2.8\,cm at step 31
(Figure~\ref{fig:interface}b).

\section{Additional Ablations}
\label{supp:ablations}

\begin{table}[!t]
  \centering\small
  \setlength{\tabcolsep}{2.5pt}
  \caption{Single-component switches of \toolname{}-Zero on OpenWAM. All variants run on the shared split of Table~\ref{tab:agents} on the same machine with paired episodes; fixed / broken counts the episodes that the variant succeeds on and the full method fails, and the reverse. Figure~\ref{fig:ablations} reports the five main switches on a larger paired set.}
  \label{tab:supp_ablation}
  \begin{tabular*}{\linewidth}{@{\extracolsep{\fill}}p{.33\linewidth}cccc@{}}
    \toprule
    Variant & SR (\%) & $\Delta$ (pp) & Fixed / broken & $p$ \\
    \midrule
    \toolname{}-Zero & 67.8 & -- & -- & -- \\
    \midrule
    Text instead of\newline imagination & 53.0 & $-14.8$ & 8 / 47 & $8{\times}10^{-8}$ \\
    No synchronization & 54.9 & $-12.9$ & 7 / 41 & $6{\times}10^{-7}$ \\
    No route & 56.8 & $-11.0$ & 7 / 36 & $9{\times}10^{-6}$ \\
    No failure-stop & 61.0 & $-6.8$ & 2 / 20 & $1{\times}10^{-4}$ \\
    No initial intervention & 62.1 & $-5.7$ & 9 / 24 & 0.014 \\
    \midrule
    Read current\newline images only & 68.6 & $+0.8$ & 10 / 8 & 0.82 \\
    No judgment & 65.5 & $-2.3$ & 4 / 10 & 0.18 \\
    No re-aiming & 67.4 & $-0.4$ & 4 / 5 & 1.00 \\
    No stop-and-close & 66.3 & $-1.5$ & 1 / 5 & 0.22 \\
    \bottomrule
  \end{tabular*}
\end{table}

\looseness=1 Table~\ref{tab:supp_ablation} runs every single-component switch on the
shared split; Figure~\ref{fig:ablations} reports the five main switches on a
larger paired set, and they keep their order here. Shared cached agent answers
keep each run identical to the full method until the switch first acts. The text variant keeps every decision and changes only the channel: an
approach is passed as the instruction followed by ``move the open gripper to
the \emph{object}'' and a close as ``close the gripper on the \emph{object}'',
each for one chunk. The last four switches in Table~\ref{tab:supp_ablation} refine individual edits rather than
enable them: each changes fewer than twenty outcomes, and none of these
differences is significant. Re-aiming matters only once the first target has gone stale,
and stop-and-close edits only when the hand already reaches the object, so
each touches few episodes.

\section{Real-Robot Setup}
\label{supp:real_robot}

Each task is built around a tempting mistake
(Figure~\ref{fig:real_robot_demo}). In box placement, a bottle lies closer to
the gripper than the requested box. In block retrieval, the red block sits
beside an open drawer. In cup placement, the robot starts holding a cup above
a basket and must place it on the cabinet instead. The first two tasks test
correcting the grasped object, and the third tests correcting the placement
goal.

\looseness=1 The bench is a Franka Research 3 with a Robotiq parallel gripper, a fixed
ZED~2i exterior camera, and a ZED~Mini wrist camera~\cite{yan2026whatmatters}. The WAM runs on a single
RTX 4090 and streams 32-step action chunks at 15\,Hz, and the arm holds while
a chunk is generated. Gemini 3.1 Flash draws each edit into the exterior and
wrist frames, which are encoded and pinned as in simulation. The agent and its
schedule are unchanged.

\section{Recovery Gallery}
\label{supp:gallery}

\begin{figure*}[t]
  \centering
  \includegraphics[width=\textwidth]{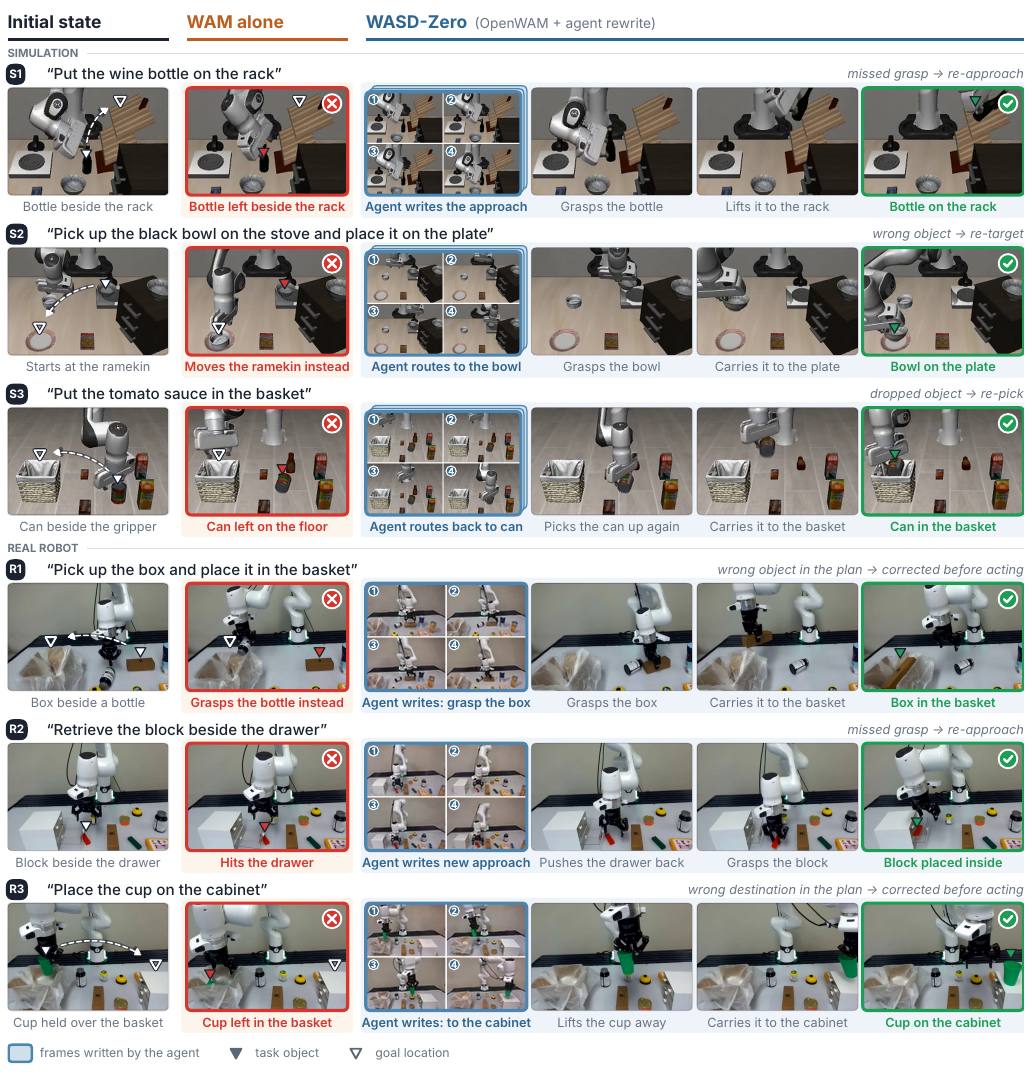}
  \caption{Recovery gallery with three episodes in simulation (S1 to S3) and three on the real robot (R1 to R3). Each row starts from a failure state, shows how the WAM alone ends, and then follows \toolname{}-Zero. The blue panel holds four of the future frames that the agent writes into the WAM's imagination, and the frames after it are the WAM's own execution, with every action generated by the WAM. In simulation, our renderer draws the written frames from the planned gripper poses; on the real robot, Gemini 3.1 Flash (Nano Banana 2) edits the current camera images. The tag above each row names the failure and the agent's fix.}
  \label{fig:supp_gallery}
\end{figure*}

\looseness=-1 In every row of Figure~\ref{fig:supp_gallery}, the WAM alone ends in failure,
while after the agent edits its imagination it carries out the corrected plan
by itself.

\section{Implementation of \toolname{}-Zero}
\label{supp:implementation}

\paragraph{WAM interface.} \looseness=-1 OpenWAM denoises with 10 flow-matching steps
and replans every 32 control steps (1.6\,s), decoding nine frames that span the
chunk for the head and wrist views. A write renders eight future frames,
encodes them with the WAM's video encoder together with the current
observation, and pins the resulting latents to the two future latent slots in
all ten denoising steps (Section~\ref{sec:imagination-editing}). Cosmos replans
every 16 steps; we change only the frame layout and the timing of writes.

\paragraph{Agent requests.} The agent is GPT-6 with high reasoning
effort, queried through a broker that replays identical requests from a
cache. A decision issues up to four kinds of requests, all reproduced
verbatim in Section~\ref{supp:prompts}: a \emph{read} that judges the
candidate chunk, a \emph{point} that locates the target on the head image, a
\emph{confirmation} on a $4{\times}$ zoom around that point, and a
\emph{route}. A read shows frames 1, 2, 4, 6, and 8 of the candidate chunk's
imagination, at 0.2, 0.4, 0.8, 1.2, and 1.6\,s, together with gripper facts
measured on the robot: finger opening, the outcome of the last close, and the
open and close commands inside the candidate chunk. The agent names the scene
state and decides whether the imagined chunk succeeds on its own; a plan that
passes runs unchanged. A median episode makes seven agent calls and takes
164\,s of wall-clock time. Table~\ref{tab:agent_requests} shows why reads must
not block execution: a single read takes about 25\,s, more than fifteen
chunks of motion, so the robot waits only at the two moments where acting on
a stale plan would waste the episode.

\paragraph{From decisions to frames.} Re-aiming lifts the confirmed
pixel to 3D by reading its surface point from the depth image and adding a
per-task grasp offset; the pre-grasp point lies 5\,cm above it. A route turns
the waypoints into eight gripper poses by Catmull--Rom smoothing and
arc-length resampling, with open fingers on the way to an object and closed
fingers on the way to a placement. A stop-and-close edit follows the WAM's
own decoded hand path to the chosen moment in frames 1 to 4, closes the
fingers in frames 5 to 7, and holds in frame 8. It needs no pointing and is
never written before the first action. To draw the poses in the head view,
we replace the current arm pixels with a background plate refreshed every
chunk and render the arm at each pose from the kinematic model. The wrist
view is synthesized by re-projecting the head and wrist RGB-D point clouds,
upsampled three times and never interpolated across depth jumps larger than
2\,cm. Pixels that were never observed are filled by LaMa. The renderer reads
no object state.

\paragraph{Synchronization.} The agent decides synchronously before the
first action and at a failure-stop. A failure-stop fires at a chunk boundary
when both fingers rest within 1.4\,mm of the closed position and move slower
than 2\,mm/s, which covers a missed grasp as well as a dropped object; after
it, the agent may also decide that no change is needed. Between these
moments, at most one read runs in the background while the robot executes the
WAM's own plan, and its edit lands at the first chunk boundary after its
measured latency, re-rendered from the hand pose at landing.

\paragraph{Oracle guidance.} \toolname{}-Zero-oracle directly
uses images from successful demonstrations as guidance. These images are
encoded into the WAM's latent space and substituted for predicted future
latents through the same imagination interface (Section~\ref{sec:imagination-editing}).
Guidance is supplied throughout execution, rather than only at the two moments when \toolname{}-Zero stops the robot for the agent.
The WAM generates the actions under this demonstration-image guidance.

\section{Post-Training and Task Gate}
\label{supp:posttraining}

We fine-tune both backbones from OpenWAM's pre-trained foundation checkpoint,
the same initialization from which the released LIBERO policy was trained,
so the two can be interpolated weight by weight. $\theta_{\mathrm{avg}}$
averages the checkpoints after 9,000, 10,500, and 12,000 updates. Annealing
from it runs 6,000 updates with a cosine schedule while raising the share of
official demonstrations to 70\%, and $\theta_{\mathrm{cos}}$ is the
checkpoint after 5,000 of them. The final weights interpolate toward the released policy
$\theta_{\mathrm{orig}}$, following WiSE-FT~\cite{wortsman2022wiseft} and
model soups~\cite{wortsman2022soups}:
\begin{equation}
\theta_{\mathrm{tune}}=\tfrac{1}{2}\,\theta_{\mathrm{cos}}
+\tfrac{1}{2}\left(0.67\,\theta_{\mathrm{avg}}+0.33\,\theta_{\mathrm{orig}}\right).
\label{eq:interpolation}
\end{equation}

\looseness=-1 For each task, the gate compares the post-trained WAM with and without
guidance on the calibration split and keeps guidance only when it gives more
successes, with ties going to the WAM alone. For OpenWAM$^{*}$, it keeps
guidance on a third of the tasks. The gate pays off only once the WAM can
recover on its own. On the original OpenWAM and on Cosmos, guidance helps on
most tasks, and a per-task choice made on a small split only adds noise: the
rule keeps guidance on about half and three quarters of the tasks and loses 66
and 19 successes on the held-out episodes against guiding every task, so we
use it with the post-trained WAM only.

\section{Agent Prompts}
\label{supp:prompts}

\newcommand{\fn}[1]{\texttt{#1}}
\newcommand{\pv}[1]{\textit{\{#1\}}}
\newcommand{\promptbox}[2]{\par\smallskip\noindent{\footnotesize\textbf{#1}}\par\nopagebreak%
  \par\nopagebreak\csname @nobreaktrue\endcsname\begin{list}{}{\setlength{\leftmargin}{0.8em}%
  \setlength{\rightmargin}{0pt}\setlength{\topsep}{1pt}\setlength{\partopsep}{0pt}}%
  \item\small\raggedright #2\end{list}}

Inspired by~\cite{sun2026agentslastexam,wang2026coopuq}, we reproduce every prompt of \toolname{}-Zero verbatim. Values in braces are
filled in at run time, and the field names of the answers are set in
monospace. Each request also passes a JSON schema that fixes the answer
fields, and an invalid answer is asked again, up to three attempts in all. The point,
confirmation, and route requests share one system prompt; \pv{instr} is the
benchmark's own instruction, and the same prompts drive the agent on Cosmos
without any change.

\promptbox{Read and judge: system}{\looseness=-1 You are the perception module of a robot
arm. You are given several images, each labelled with what it shows, and you
answer in the JSON schema.}

\promptbox{Read and judge: user}{Task instruction: ``\pv{instr}''. Image 1 is
the robot's head camera now (real). Image 2 is the robot's wrist camera now
(real). Image 3 is a scene from a demonstration of this task, recorded in
another scene, with the target object circled in green; it only shows which
object is the target. Image 4 is the robot's own imagination of the coming
segment (the next 1.6 seconds) if nothing is changed: each column is one
imagined moment, labelled with its time from now, the imagined head view on
top and the imagined wrist view below. Image 4 is a prediction, not a camera
image. Image 5 is a close-up of the gripper fingers cut from the wrist camera
now (real). Image 6 shows the same close-up cut from each imagined wrist view
of image 4, labelled with its time from now (a prediction, not a camera
image). Gripper facts (measured from the finger joints, not from the images):
\pv{facts} Gripper command facts of the robot's own plan for this segment
(exact values read from the model's action plan, not an estimate; if nothing
is written in this segment, the robot executes exactly this; steps 1 to 32
are the 1.6 seconds that image 4 shows): \pv{act} When judging whether the
robot's own plan will do this segment right, use both the images and this
gripper command fact.\pv{hist} Answer three things. 1. \fn{state}: where the
task stands now, judged from the real images and the gripper facts:
``not\_reached'' (the hand has not reached the target object yet),
``grasping'' (the hand is at the target object and trying to grasp it, but
does not hold it), ``holding\_target'' (the target object is held in the
gripper), ``holding\_other'' (the gripper holds something that is not the
target object), ``placed'' (the target object is already where the
instruction says to put it). 2. \fn{write}: the current sub-goal is to grasp
the target object while it is not held, and to put it where the instruction
says while it is held. If the robot goes on as image 4 shows, does this
segment move that sub-goal forward in the right direction? If yes, set
\fn{write} to false (the robot keeps its own plan). If no, set \fn{write} to
true (the plan of this segment will be replaced). 3. \fn{why}: one short
sentence. Also answer two more things. 4. \fn{own\_ok}: if the robot goes on
as image 4 shows, will its own plan do this segment right? 5. \fn{draw} (used
only when \fn{own\_ok} is false): ``approach'' (the open hand moves on toward
the target object; for a hand that has not reached a position where it can
grasp the object yet, or that moves the wrong way) or ``close'' (the fingers
close on the target object; for an imagination in which the hand already
reaches a position where it can grasp the object but does not close there, or
leaves it before closing). The columns of image 4 and image 6 are numbered.
For ``close'', set \fn{close\_frame} to the number of the imagined moment of
image 4 where the hand is best placed to grasp the target object; for
``approach'', \fn{close\_frame} is not used.}

\noindent{\footnotesize Images, each with a 36-pixel caption strip: (1) head
camera, $800{\times}640$; (2) wrist camera; (3) demonstration frame with the
target circled; (4) imagined frames 1, 2, 4, 6, 8, head above wrist,
$1632{\times}542$; (5) gripper close-up now, $560{\times}400$; (6) the same
close-up from each imagined frame. Answer: \fn{state} (five values above),
\fn{write}, \fn{why}, \fn{own\_ok}, \fn{draw} $\in$ \{approach, close\},
\fn{close\_frame} $\in \{1,\dots,5\}$. The decision uses \fn{own\_ok};
\fn{write} is only logged.\par}

\promptbox{Point, confirm, and route: system}{You are the perception module of
a robot arm. You look at one camera image and answer in the JSON schema.}

\promptbox{Point, first time: user}{Task instruction: ``\pv{instr}''. The
image is the robot's head camera, 800 x 640 pixels (width x height). A light
grid is drawn every 40 pixels; the numbers along the top and left edges are
pixel coordinates (origin at the top-left corner, x to the right, y
downward). Find the object the robot must pick up for this task (the object
to be moved, not the place it goes to). Give the pixel coordinates (integers,
$0 \le x < 800$, $0 \le y < 640$) of the centre of that object. If several
identical objects are visible, use the instruction's wording (for example
`between the plate and the ramekin') to choose the right one. Put the
object's name in \fn{object} and one short sentence in \fn{why}. Reference
images: image 2 is a scene from a demonstration of this task with the target
object circled in green; image 3 is a close-up of that object. Find the same
object in image 1 and give its pixel coordinates in image 1. Second question:
where should the robot hand go first, before it reaches in to grasp that
object? If the target is inside a container, a drawer or a cabinet, point at
the empty space just in front of its opening; if the hand can simply come
from above, point at the target itself. Give that point as pixel coordinates
of image 1 in \fn{approach\_x} / \fn{approach\_y} (integers,
$0 \le x < 800$, $0 \le y < 640$) and say which case it is in
\fn{approach\_kind}: ``entrance'' (empty space in front of an opening) or
``target'' (the target itself).}

\promptbox{Point, re-aim: user}{Task instruction: ``\pv{instr}''. Image 1 is
the robot's head camera now, 800 x 640 pixels (width x height). A light grid
is drawn every 40 pixels; the numbers along the top and left edges are pixel
coordinates (origin at the top-left corner, x to the right, y downward).
Image 2 is a scene from a demonstration of this task with the target object
circled in green. Image 3 is the robot's wrist camera now. Where is the
\pv{obj} now? If it is already in the gripper, point at it in the gripper.
Give its pixel coordinates in image 1 (integers, $0 \le x < 800$,
$0 \le y < 640$) in \fn{x} / \fn{y}, set \fn{in\_gripper} to true if it is
held in the gripper (false otherwise), and put the object's name in
\fn{object}. Second question: where should the robot hand go first, before it
reaches in to grasp the \pv{obj}? If the target is inside a container, a
drawer or a cabinet, point at the empty space just in front of its opening;
if the hand can simply come from above, point at the target itself. Give that
point as pixel coordinates of image 1 in \fn{approach\_x} / \fn{approach\_y}
(integers, $0 \le x < 800$, $0 \le y < 640$) and say which case it is in
\fn{approach\_kind}: ``entrance'' (empty space in front of an opening) or
``target'' (the target itself). One short sentence in \fn{why}.}

\promptbox{Confirm: user}{Task instruction: ``\pv{instr}''. Image 1 is the
robot's head camera now, 800 x 640 pixels, with a light grid every 40 pixels.
The red ring marks a point that an earlier answer gave as the target object
of the task\pv{obj}. Image 2 is a 4x zoom of the area around that point; the
point is at the centre of the crosshair. Look closely: is the marked point on
the target object itself (the object the instruction says to pick up or
move), not on a different object, a container, the table or the robot? Set
\fn{is\_target} to true or false and give one short sentence in \fn{why}.}

\noindent{\footnotesize Here \pv{obj} reads `` (its earlier answer named it
``\pv{obj}'')'' when a name is known. After a rejection, the next re-aim
appends the note below.\par}

\promptbox{Re-aim after a rejected confirmation: appended note}{\looseness=-1 Note: an
earlier answer pointed at pixel (\pv{x}, \pv{y}) of image 1, and a close look
showed that point is NOT on the target object. Find the actual target object
and point at it; do not give that same spot again.}

\promptbox{Route to the grasp: user}{\looseness=-1 Task instruction: ``\pv{instr}''. Image 1
is the robot's head camera now, 800 x 640 pixels (width x height), with a
light grid every 40 pixels (the numbers along the top and left edges are pixel
coordinates; origin top-left, x to the right, y downward). The darkened strips
at the left and right edges are outside the usable area: x must be from
\pv{x0} to \pv{x1} and y from \pv{y0} to \pv{y1}. The red cross is the object
the robot must grasp; the blue circle is the robot's grip point now (the point
between the two fingers, inside the hand). Plan the route of the grip point
from where it is now to the grasp: give 1 to 3 waypoints in order. Each
waypoint is a pixel in image 1 that lies on a surface or an object, plus
\fn{height\_cm}, the height of the grip point above that surface in
centimetres (0 = touching it). The LAST waypoint must be the grasp contact
point: where the grip point is when the fingers wrap the object under the red
cross (its pixel ON that object, height 0 to a few centimetres). This route
ends at the grasp: do NOT continue to where the object will be placed
afterwards (a basket, plate or drawer is not part of this route). Earlier
waypoints should keep the hand clear of obstacles (a cabinet, a drawer edge,
other objects). Also give \fn{hover\_height\_cm}: how high above the contact
point the grip point should be just before it descends to grasp. Give one
short sentence in \fn{why} per waypoint and one overall.}

\promptbox{Route to the placement: user}{Task instruction: ``\pv{instr}''.
Image 1 is the robot's head camera now, 800 x 640 pixels (width x height),
with a light grid every 40 pixels (the numbers along the top and left edges
are pixel coordinates; origin top-left, x to the right, y downward). The
darkened strips at the left and right edges are outside the usable area: x
must be from \pv{x0} to \pv{x1} and y from \pv{y0} to \pv{y1}. The robot is
holding the object; the blue circle is the robot's grip point now. Plan the
route of the grip point from where it is now to where the object must be
placed: give 1 to 3 waypoints in order. Each waypoint is a pixel in image 1
that lies on a surface or an object, plus \fn{height\_cm}, the height of the
grip point above that surface in centimetres. The LAST waypoint must be the
place position: where the grip point is when the object is set down at its
destination. Earlier waypoints should keep the held object clear of
obstacles. Give hover\_height\_cm as the height above the place position just
before setting the object down. Give one short sentence in \fn{why} per
waypoint and one overall.}

\noindent{\footnotesize The route answer is a list \fn{points} of 1 to 3
items, each with \fn{x}, \fn{y}, \fn{height\_cm}, and \fn{why}, plus
\fn{hover\_height\_cm} and an overall \fn{why}.\par}

\end{newcontent}
\fi

\end{document}